\pdfoutput=1

\documentclass{article}

\PassOptionsToPackage{table}{xcolor}

\usepackage{microtype}
\usepackage{graphicx}
\usepackage{subcaption}
\usepackage{booktabs} %
\usepackage{multirow}
\usepackage{tabularx} %
\usepackage{afterpage} %
\usepackage{pifont} %
\usepackage{soul}

\usepackage{hyperref}
\usepackage{xurl} %
\usepackage{fontawesome5} %
\usepackage{twemojis} %
\usepackage[preprint]{icml2027}

\usepackage{amsmath}
\usepackage{amssymb}
\usepackage{mathtools}
\usepackage{amsthm}

\usepackage[capitalize,noabbrev]{cleveref}

\theoremstyle{plain}

\theoremstyle{definition}

\theoremstyle{remark}

\usepackage[disable,textsize=tiny]{todonotes}
\usepackage{pgfplots} %
\usepackage{pgfplotstable}
\usepackage{listings} %
\lstdefinestyle{agentdoc}{basicstyle=\ttfamily\scriptsize, breaklines=true, columns=fullflexible, keepspaces=true,
  frame=single, rulecolor=\color{black!20}, xleftmargin=3pt, xrightmargin=3pt, aboveskip=4pt, belowskip=4pt}
\pgfplotsset{compat=1.18}
\usetikzlibrary{arrows.meta}
\definecolor{reinsSol}{HTML}{2E6A93}   %
\definecolor{reinsGemini}{HTML}{2A9D8F}   %
\definecolor{reinsOpus}{HTML}{C8553D}   %
\definecolor{reinsRef}{HTML}{6F665C}   %
\definecolor{reinsGrid}{HTML}{ECE5D8}
\definecolor{reinsTF}{HTML}{E59AA8}   %
\definecolor{reinsHaz}{HTML}{B3243A}   %
\definecolor{reinsInk}{HTML}{23201D}
\definecolor{reinsCream}{HTML}{F8F1E4}  %
\definecolor{reinsAgent}{HTML}{1F3F5B}   %
\definecolor{reinsAcc}{HTML}{D9962B}   %
\definecolor{reinsPer}{HTML}{2F7A4F}   %
\tikzset{
  photo tag/.style={font=\sffamily\bfseries\scriptsize, text=white, inner sep=1.5pt},
  photo tag dark/.style={photo tag, text=reinsInk},
  photo note/.style={font=\sffamily\bfseries\tiny, text=white, fill=reinsInk, fill opacity=0.8, text opacity=1, inner sep=1.5pt, align=left},
}
\pgfplotsset{
  reins axis/.style={
    width=\columnwidth, height=0.68\columnwidth,
    axis lines=left, tick align=outside, axis line style={reinsRef},
    grid=major, grid style={reinsGrid, line width=0.3pt},
    tick label style={font=\scriptsize, text=reinsRef},
    label style={font=\footnotesize},
    legend style={draw=none, fill=none, font=\scriptsize},
    unbounded coords=jump,
  },
  sol/.style={color=reinsSol, mark=square*, mark size=1.8pt, line width=1pt},
  gemini/.style={color=reinsGemini, mark=diamond*, mark size=2.5pt, line width=1pt},
  opus/.style={color=reinsOpus, mark=*, mark size=1.8pt, line width=1pt},
  reference/.style={reinsRef, dashed, line width=0.6pt, no marks, forget plot},
  value labels/.style={
    nodes near coords={\pgfmathprintnumber[fixed, precision=1, fixed zerofill]{\pgfplotspointmeta}},
    every node near coord/.append style={font=\tiny, #1},
  },
}

\colorlet{reinsRow}{reinsAcc!20!white} %

\newcommand{\method}{\textsc{Reins}}
\newcommand{\cfg}[1]{\textsc{#1}}
\newcommand{\cfgCam}{\cfg{Cam}}         %
\newcommand{\cfgDepSeg}{\cfg{DepSeg}}   %
\newcommand{\cfgBEV}{\cfg{BEV}}         %
\newcommand{\cfgGT}{\cfg{GT}}           %

\newif\ifshowedits

\newcommand{\addeditor}[3]{%
  \definecolor{#1color}{rgb}{#3}
  \expandafter\newcommand\csname #1\endcsname[1]{%
  \ifshowedits
    {\color{#1color} ##1}%
  \else
    {##1}%
  \fi
  }%
  \expandafter\newcommand\csname #1rmk\endcsname[1]{%
  \ifshowedits
    {\color{#1color} {\bf [#2: ##1]}}
  \fi
  }%
  \expandafter\newcommand\csname #1rpl\endcsname[2]{%
  \ifshowedits
    {\color{#1color} ##1 \sout{##2}}
  \else
    {##1}
  \fi
  }%
}

\addeditor{alex}{AB}{0.4, 0.0, 1.0}
\addeditor{elias}{Elias}{0, 0.5, 0.5}
\addeditor{eloi}{Eloi}{0,.5,.2}
\addeditor{monia}{Monika}{.8,.2,.1}
\addeditor{AC}{Amaia}{0.75, 0.0, 0.55}
\showeditsfalse

\icmltitlerunning{Agentic Autonomous Driving}

\begin{document}

\twocolumn[
  \icmltitle{\texorpdfstring{\raisebox{-0.32\height}{\includegraphics[height=2.1em]{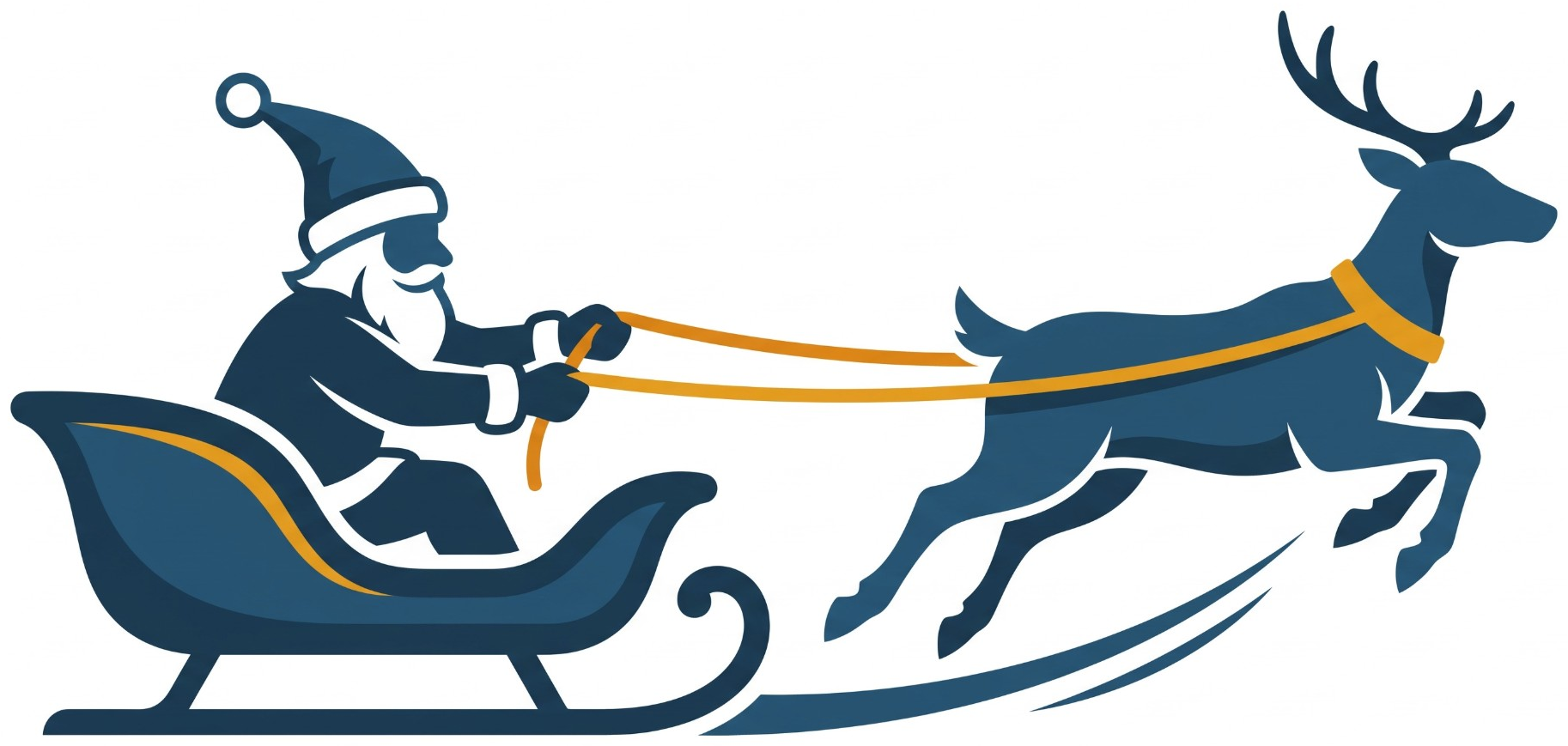}}\hspace{0.45em}}{}\method{}: Agentic Autonomous Driving}

  \icmlsetsymbol{equal}{*}

  \begin{icmlauthorlist}
    \icmlauthor{Ellington Kirby}{equal,valeo}
    \icmlauthor{Elias Ramzi}{equal,valeo}
    \icmlauthor{\'Eloi Zablocki}{valeo}
    \icmlauthor{Monika Wysocza\'nska}{valeo}\\
    \icmlauthor{Amaia Cardiel}{valeo,UGA}
    \icmlauthor{Andrei Bursuc}{valeo}
    \icmlauthor{Alexandre Boulch}{valeo}
  \end{icmlauthorlist}

  \icmlaffiliation{valeo}{valeo.ai, Paris, France}
  \icmlaffiliation{UGA}{APTIKAL, LIG, Universit\'{e} Grenoble Alpes, Grenoble, France}

  \icmlcorrespondingauthor{Elias Ramzi}{elias.ramzi@valeo.com}

  \icmlkeywords{Autonomous Driving, Large Language Models, Agents, CARLA, ICML}

  \vskip 0.2in
  \begin{minipage}{\textwidth}
  \centering
  \pgfplotstableread[col sep=comma]{figures/data/teaser_b2d_f2d.csv}\teaserbf
  \begin{minipage}[b]{0.25\textwidth}
    \centering
    \begin{tikzpicture}[
      x=1pt, y=1pt, font=\sffamily\scriptsize,
      card/.style={rounded corners=3pt, minimum width=100pt, inner sep=2pt, align=center},
      flow/.style={-{Latex[length=3.5pt]}, semithick},
      chip/.style={rounded corners=2pt, fill=white, draw=reinsPer, text=reinsPer, inner sep=1.5pt, font=\sffamily\tiny},
    ]
      \path[use as bounding box] (-63,-120) rectangle (55,2);
      \node[card, anchor=north, fill=reinsCream, text=reinsAgent] (observe) at (0,2)
        {\textbf{\faVideo\ Sensors and route}};
      \draw[rounded corners=4pt, fill=reinsCream!45, draw=reinsAcc, dashed]
        (-50,-76) rectangle (50,-25);
      \node[fill=white, inner sep=1pt, text=reinsAcc, font=\sffamily\bfseries\tiny] at (0,-25) {\method{}};
      \node[chip, draw=reinsAcc, text=reinsInk] (guide) at (-30,-37) {Guide};
      \node[chip] (tools) at (0,-37) {Tools};
      \node[chip, draw=reinsSol, text=reinsSol] (sandbox) at (30,-37) {Code};
      \node[card, minimum width=90pt, fill=reinsAgent, text=white] (agent) at (0,-59)
        {\textbf{\faBrain\ Agent}\\Gemini, Claude, Sol, \ldots};
      \draw[reinsAcc, semithick] (guide.south) -- (guide.south |- agent.north)
        (tools.south) -- (tools.south |- agent.north)
        (sandbox.south) -- (sandbox.south |- agent.north);
      \node[card, anchor=north, fill=reinsCream, text=reinsInk, minimum height=32pt] (drive) at (0,-88) {};
      \node[font=\sffamily\bfseries\scriptsize, text=reinsAgent] at (0,-96)
        {\faCarSide\ Execute trajectory};
      \node[fill=reinsAgent, rounded corners=1pt, text=white, inner sep=1.3pt, font=\tiny] at (-29,-108) {\faPause};
      \foreach \tick in {-18,-12,-6,0,6,12,18}
        \fill[reinsAcc, rounded corners=0.5pt] (\tick-2,-111) rectangle (\tick+2,-105);
      \node[fill=reinsAgent, rounded corners=1pt, text=white, inner sep=1.3pt, font=\tiny] at (29,-108) {\faPause};
      \draw[flow, reinsAgent] (observe.south) -- (0,-22);
      \draw[flow, reinsAcc] (0,-76) -- (drive.north);
      \draw[flow, reinsRef, dashed, rounded corners=3pt] (drive.west) -- (-61,-104) |- (observe.west);
    \end{tikzpicture}\\[-1pt]
    {\footnotesize (a) CARLA evaluation}
  \end{minipage}\hfill
  \begin{minipage}[b]{0.36\textwidth}
    \input{figures/teaser_a}\\[-1pt]
    \centering{\footnotesize (b) A painted wall across the road}
  \end{minipage}\hfill
  \begin{minipage}[b]{0.355\textwidth}
    \centering
    \begin{tikzpicture}
      \begin{axis}[
        reins axis, scale only axis, width=0.80\linewidth, height=94.3pt,
        xmin=76, xmax=98, ymin=45, ymax=93,
        xtick={80,85,90,95}, ytick={50,60,70,80,90},
        xlabel={Bench2Drive DS $\rightarrow$}, xlabel style={font=\scriptsize, yshift=3pt},
        ylabel={Fail2Drive HM $\rightarrow$}, ylabel style={font=\scriptsize, yshift=-4pt},
        clip=false,
        legend style={at={(0.99,0.02)}, anchor=south east, font=\tiny, fill=white, draw=none, inner sep=0.5pt, row sep=-2pt, nodes={inner sep=1pt}},
        legend cell align=left,
      ]
        \addplot[only marks, mark=*, mark size=1.8pt, reinsRef, restrict expr to domain={\thisrow{group}}{0:0}] table[x=b2d_ds, y=f2d_hm] {\teaserbf};
        \addlegendentry{Cameras}
        \addplot[only marks, mark=square*, mark size=1.6pt, reinsRef, restrict expr to domain={\thisrow{group}}{1:1}] table[x=b2d_ds, y=f2d_hm] {\teaserbf};
        \addlegendentry{Cameras + LiDAR}
        \addplot[only marks, mark=*, mark size=2.4pt, reinsSol, forget plot, restrict expr to domain={\thisrow{group}}{2:2}] table[x=b2d_ds, y=f2d_hm] {\teaserbf};
        \addplot[only marks, mark=*, mark size=2.4pt, reinsGemini, forget plot, restrict expr to domain={\thisrow{group}}{3:3}] table[x=b2d_ds, y=f2d_hm] {\teaserbf};
        \addplot[only marks, mark=*, mark size=2.4pt, reinsOpus, forget plot, restrict expr to domain={\thisrow{group}}{4:4}] table[x=b2d_ds, y=f2d_hm] {\teaserbf};
        \begin{scope}[every node/.style={font=\fontsize{5.1}{5.8}\selectfont, text=reinsRef, inner sep=1.5pt}]
          \node[anchor=west, xshift=1.5pt] at (axis cs:77.74,48.5) {ORION};
          \node[anchor=west, xshift=1.5pt] at (axis cs:85.07,62.2) {SimLingo};
          \node[anchor=west, xshift=1.5pt] at (axis cs:90.58,65.6) {BLUE};
          \node[anchor=north west, xshift=1pt, yshift=2pt] at (axis cs:92.59,72.3) {MCL-VLA};
          \node[anchor=north, xshift=-6pt, yshift=-1pt] at (axis cs:90.95,71.9) {FIVE-VLA};
          \node[anchor=west, xshift=1.5pt] at (axis cs:95.20,74.8) {TFv6};
          \node[anchor=east, xshift=-2pt] at (axis cs:96.34,78.3) {BridgeDrive};
          \node[anchor=south, yshift=2.5pt, font=\fontsize{6.5}{7.2}\selectfont, align=center, text=reinsSol] at (axis cs:87.10,72.3) {{\fontsize{7.5}{8.2}\selectfont\method{}}\\GPT-6.2 Sol};
          \node[anchor=east, xshift=-3pt, font=\fontsize{6.5}{7.2}\selectfont, align=center, text=reinsOpus] at (axis cs:82.94,73.3) {{\fontsize{7.5}{8.2}\selectfont\method{}}\\Opus~5.5};
          \node[anchor=east, xshift=-2pt, font=\fontsize{6.5}{7.2}\selectfont, align=center, text=reinsGemini] at (axis cs:94.52,89.4) {{\fontsize{7.5}{8.2}\selectfont\method{}}\\Gemini~4 Neon};
        \end{scope}
      \end{axis}
    \end{tikzpicture}\\[-1pt]
    {\footnotesize (c) Driving performance and generalization}
  \end{minipage}
  \captionsetup{hypcap=false}%
  
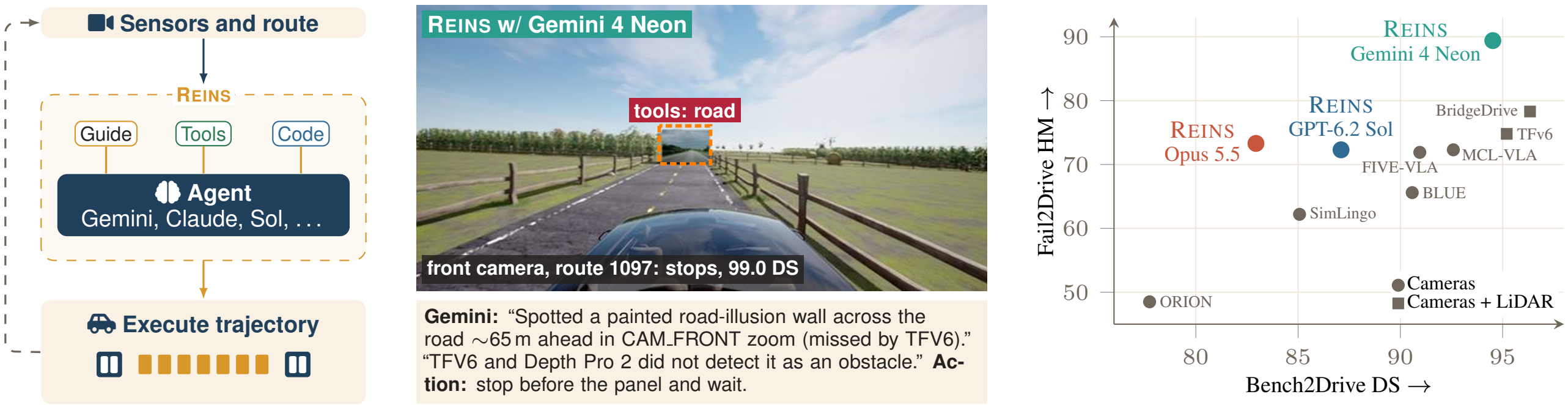
\captionof{figure}{\textbf{Agentic Autonomous Driving.}
  (a)~A general-purpose frontier agent, e.g., Gemini~4 Neon or Claude Opus~5.5, receives sensor readings, route waypoints, a driving guide and a set of tools. It calls tools and runs code to produce a trajectory, which CARLA executes.
  (b)~On a Fail2Drive route, perception tools (e.g., depth) read a painted wall as open road. Gemini~4 Neon inspects the frame, recognizes the wall and stops.
  (c)~Bench2Drive driving score (DS) against Fail2Drive harmonic mean (HM) on generalization routes.}
  \label{fig:teaser}
\end{minipage}
  \vskip 0.2in
]

\printAffiliationsAndNotice{\icmlEqualContribution}

\begin{abstract}
Agents autonomously write software and run experiments, yet struggle to drive, a skill most humans learn in hours.
We show that with a simple harness and access to tools, they drive competitively from sensor inputs alone.
To evaluate Agentic Autonomous Driving, \method{} runs a general-purpose agent on existing closed-loop driving benchmarks: the agent looks at the cameras, calls perception tools, writes its own code, and commits to a driving trajectory.
In the CARLA simulator, Gemini~4 Neon sets a new camera-only state-of-the-art result on Bench2Drive ahead of GPT-6.2 Sol and Claude Opus~5.5, and sets a new state-of-the-art on Fail2Drive's long-tail scenarios, ahead of every method that drives from sensors, LiDAR included.
With privileged perception, every agent drives nearly perfectly.
Explaining how the controller executes trajectories matters more than improving perception.
Our code is publicly available at \href{https://valeoai.github.io/Reins/}{valeoai.github.io/Reins/}.
\end{abstract}

\section{Introduction}
\label{sec:intro}
Frontier reasoning models write code~\citep{https://doi.org/10.48550/arxiv.2310.06770,https://doi.org/10.48550/arxiv.2405.15793,anthropic2025claudecode,openai2025codex}, edit images~\citep{google2026nanobanana3,openai2025gpt4oimage,blackforestlabs2025flux1kontext}, and solve Millennium Prize problems in mathematics~\citep{openai2026navierstokes}. These systems are agentic: they dispatch self-contained instances and work autonomously on long, multi-step tasks~\citep{kwa2025measuring,Xie_2024}. The areas of work where these agentic systems are \textbf{not} demonstrating super-human capabilities are rapidly shrinking, with the notable exception of interacting with the physical world. Despite the growing body of research demonstrating the capacity of frontier systems at robotic manipulation and other 3D tasks~\citep{https://doi.org/10.48550/arxiv.2204.01691,Liang_2023,https://doi.org/10.48550/arxiv.2307.05973,https://doi.org/10.48550/arxiv.2503.20020,https://doi.org/10.48550/arxiv.2611.09892,https://doi.org/10.48550/arxiv.2606.19980}, these systems are frequently criticized for their inability to operate a motor vehicle~\citep{lecun2022path,ramabadran2026drivingbench}. Moravec's paradox~\citep[p.~15]{moravec1988mind} states that perceptual and motor skills are the hardest for machines, while abstract reasoning is comparatively easy: a human learns to drive after a few hours of supervision, while a frontier language model that writes whole software projects still struggles.

Autonomous driving has traditionally relied on purpose-built driving policies, typically learned by imitating expert demonstrations. End-to-end networks learn such policies directly, mapping raw sensor inputs to future trajectories~\citep{Jaeger_2023,https://doi.org/10.48550/arxiv.2512.20563}. Vision-language-action models (VLAs) take this idea further by building on pretrained vision-language models, fine-tuning them to produce driving actions and thereby inheriting their general world knowledge~\citep{Renz_2025,Ling_2026,https://doi.org/10.48550/arxiv.2602.08440}. Language models have also been prompted or fine-tuned to drive directly, but they still fall short of VLAs~\citep{mao2023gptdriver,mao2024agentdriver,sima2024drivelm,shao2024lmdrive,look2026claudedrives}.

Such specialized models now handle common situations well: on the closed-loop Bench2Drive benchmark~\citep{Jia_2024} in the CARLA simulator~\citep{https://doi.org/10.48550/arxiv.1711.03938}, they complete most routes (each holding a safety-critical scenario) with few infractions~\citep{Renz_2025,https://doi.org/10.48550/arxiv.2512.20563,liu2026bridgedrive}.
What remains hard is long-tail driving: rare situations such as roadworks, unusual signs or obstacles on the road~\citep{li2022coda}.
Training data contain few, if any, examples of such scenarios, so learned policies often struggle with them.
On the generalization routes of Fail2Drive~\citep{Gerstenecker_2026}, the strongest policies show a significant performance drop.
\autoref{fig:teaser}b shows such a case: a panel stands across the road, printed with a photo of the road continuing behind it.
Birds-Eye-View segmentation (BEV) and image-based depth estimation methods miss the wall and report open road.
Addressing these failures can require collecting new demonstrations and retraining.
Frontier agentic systems are an attractive alternative: their broad knowledge and access to tools could let them adapt to such situations. Yet they must first match dedicated driving models on common situations.

We demonstrate that with simple harness design and access to tools, frontier language models are already capable of driving competitively in closed-loop simulation, from sensor inputs alone. We introduce \method{}, a harness and evaluation protocol for agentic autonomous driving (\autoref{fig:teaser}a). 
 We cast driving as tool use~\citep{https://doi.org/10.48550/arxiv.2210.03629,Schick_2023,suris2023vipergpt,gupta2023visprog}: the agent looks at the cameras and the route, calls perception tools such as depth estimation~\citep{hu2026depth} or segmentation~\citep{carion2025sam3segmentconcepts}, checks a candidate trajectory against the obstacles it perceives, and commits to it. The simulator only executes the plans: every driving decision comes from the agent. In \autoref{fig:teaser}b, Gemini~4 Neon~\citep{2026gemini4neon} receives the same wrong perception, yet it looks at the camera, recognizes the panel, and stops.

With \method{}, Gemini~4 Neon sets a new state-of-the-art for camera-only methods on Bench2Drive, and a new state-of-the-art on Fail2Drive, where it is the only method that does not degrade on the generalization routes, followed by GPT-6.2 Sol and Claude Opus~5.5 (\autoref{fig:teaser}c). These results demonstrate the potential of generalist methods at autonomous driving, rather than the merits of any specific method to apply frontier models to driving. Our approach does illustrate several key issues for the construction of embodied agentic harnesses, primarily the need to explain to the agent how its car executes a plan, and then the importance of perception.

\method{} measures the quality of the driving decisions apart from their latency: the agent runs off-board, on the vendor's servers, and the simulator waits while it thinks. Bringing such an agent on board and to real time is the next step.

Our contributions are:
\begin{itemize}
  \item \method{}, a simple and uniform way to run frontier agents, used as is, on existing closed-loop driving benchmarks: an isolated agent, a fixed interface to the simulator, and perception tools. We release the harness, the prompt and the operator guide.
  \item An evaluation of three frontier agents on Bench2Drive and Fail2Drive from sensor inputs alone: Gemini~4 Neon sets a new state-of-the-art among camera-only methods on Bench2Drive and among all sensor-based methods on Fail2Drive, LiDAR included.
  \item Lessons for embodying agents: agents need an explanation of how the car executes their plans; without it, even the ground-truth scene does not help. Once it is given, perception is the remaining bottleneck: with privileged information, every agent drives nearly perfectly. Perception capabilities rapidly improve with new model releases.
  \item An analysis of how the agents drive: the tools they write, how they check perception tools against the camera, and what a drive costs.
\end{itemize}

\section{Related Work}
\label{sec:related}

\subsection{Agentic Systems}
\label{sec:related:agentic}

Large language models were first used as general-purpose predictors that answer a prompt in a single pass~\citep{https://doi.org/10.48550/arxiv.2005.14165}.
Letting the model interleave reasoning with tool calls, and observe their results, turns it into an agent that works through a task step by step~\citep{https://doi.org/10.48550/arxiv.2210.03629,Schick_2023}.
For vision, visual programming lets a language model compose perception modules: VisProg~\citep{gupta2023visprog} and ViperGPT~\citep{suris2023vipergpt} write a program that calls detectors, depth estimators and other models to answer a question about an image.
The agents in \method{} do the same within a drive, writing scripts that call depth and segmentation models or a driving network's perception, but in closed loop, where every answer drives the next action.
As these agents take on longer tasks, the interface around the model becomes as important as the model itself: SWE-agent resolves more GitHub issues with the same model, only by redesigning the commands it can use~\citep{https://doi.org/10.48550/arxiv.2405.15793,https://doi.org/10.48550/arxiv.2310.06770}.
Production harnesses such as Claude Code~\citep{anthropic2025claudecode} and Codex~\citep{openai2025codex} build on this insight, combining a frontier model with file editing, shell access, context compaction, and sub-agents to complete long software tasks with little supervision.
\method{} brings this harness-centric design to driving.

\input{figures/reins_loop}

\subsection{Agents for Physical AI}
\label{sec:related:physical}

Language models first reach robots as high-level planners that call learned skills~\citep{https://doi.org/10.48550/arxiv.2204.01691,Liang_2023,https://doi.org/10.48550/arxiv.2307.05973}, and recent systems let a vision-language model direct a low-level vision-language-action policy through language commands~\citep{https://doi.org/10.48550/arxiv.2502.19417,https://doi.org/10.48550/arxiv.2503.20020}.
Agentic manipulation policies go further: a frontier model commands a robot arm directly through perception and motion tools, without demonstrations~\citep{https://doi.org/10.48550/arxiv.2611.09892}, and coding agents improve robot policies from physical feedback~\citep{https://doi.org/10.48550/arxiv.2606.19980}.
Agents for the physical world are an active research topic, yet autonomous driving remains almost untouched.

\subsection{From Imitation Learning to Agentic Driving}
\label{sec:related:driving}

In CARLA, the strongest driving policies learn by imitation from an expert that sees the true scene~\citep{https://doi.org/10.48550/arxiv.1912.12294,beisswenger2024pdmlite}.
TransFuser~\citep{Chitta_2023} fuses camera and LiDAR features with a transformer to predict the future path; its successors refine the expert, the training data and the outputs~\citep{Jaeger_2023,https://doi.org/10.48550/arxiv.2512.20563}, and with cameras only, TransFuser~v6 reaches a driving score of 91.6 on Bench2Drive.
Other end-to-end networks chain perception, prediction and planning in a single model~\citep{Wu_2022,Hu_2023,https://doi.org/10.48550/arxiv.2503.07656}.
These networks map sensors straight to a path and lack flexibility: they cannot follow an instruction, explain a decision or reason about a situation absent from their data.
Vision-language-action models (VLAs) bring this flexibility by building the policy on a pretrained vision-language model~\citep{Renz_2025,Fu_2025,Zhou_2025,https://doi.org/10.48550/arxiv.2603.14972}, and the best reach a driving score of 92.6 from images alone~\citep{cardiel2026mclvla}.
But their backbones are small compared to the latest language models~\citep{https://doi.org/10.48550/arxiv.2412.19437,https://doi.org/10.48550/arxiv.2508.06471} and fine-tuned on fixed driving datasets, so they lose much of the generalization the long tail requires: on Fail2Drive, the strongest VLAs lose 15 to 23\% of their harmonic mean when the scenarios shift~\citep{Gerstenecker_2026,Ling_2026,https://doi.org/10.48550/arxiv.2602.08440,https://doi.org/10.48550/arxiv.2609.18623,cardiel2026mclvla}.
\method{} instead relies on frontier models, trained at scale on broad data, which bring this generalization without being fine-tuned for driving.
Yet, first attempts at agentic driving mostly leave the wheel to a planner or a driving network.
Claude picks a classical planner, a turn and a target speed once per simulated second~\citep{look2026claudedrives}.
AutoAgent0~\citep{https://doi.org/10.48550/arxiv.2610.18866} calls a vision-language model to select a recovery maneuver when the proposals of a frozen driving policy are rejected, and ROSE-Drive~\citep{https://doi.org/10.48550/arxiv.2611.30438} orchestrates frozen driving models with skills, perception tools and controllers.
In DrivingBench~\citep{ramabadran2026drivingbench}, frontier models drive a real car through tools, but around a low-speed cone course in an empty parking lot.
In \method{}, the agent perceives the scene and plans every trajectory itself, in dense traffic with other road users, and a controller only tracks it.

\section{\method{}}
\label{sec:method}

\method{} lets a frontier agent drive in the CARLA simulator from its native vendor harness. The agent perceives the scene and plans every trajectory itself; the simulator only executes its plans. We aim to understand how close agents are to state-of-the-art driving policies, and what they lack. The agent drives through a few commands (\autoref{sec:method:loop}), learns how the car executes its plans from a short operator guide (\autoref{sec:method:agent}), and perceives the scene with perception tools of increasing capability (\autoref{sec:method:perception}). \autoref{sec:method:isolation} details how each run is isolated.

\subsection{Driving Loop}
\label{sec:method:loop}
The agent drives through a probe daemon: a CARLA leaderboard plug-in that exposes the simulation through a text protocol of JSON commands (\autoref{fig:method}).
The simulation runs synchronously at 20\,Hz, and the daemon holds it paused at every tick until the agent sends a command that advances time. The agent can deliberate for as long as it needs without the scene changing, and only the ticks it chooses to drive count against the route's time budget.

A \texttt{percept} command returns the ego state (speedometer, IMU and GNSS), the route as a few waypoints in the ego frame with the next turn command, and the latest image from every camera.
The main driving command, \texttt{apply\_plan}, takes a short trajectory in the ego frame, a target speed and the number of ticks to drive (a burst), which the agent chooses for every command.
A PID controller tracks the trajectory while the simulation runs; the daemon then pauses again and returns the outcome of the burst together with the next observation, so each decision costs a single round trip.
Every driving command must carry a written justification, which the daemon logs with the command and its outcome.
A \texttt{clearance} command converts points the agent believes are occupied into clearances to the car's body, now and along a candidate trajectory.
The agent also has a code tool: it writes Python scripts that read the camera frames and their calibration, and runs them in a sandbox (\autoref{sec:method:isolation}).
The agent decides what to look at, which tools to call, which scripts to write, and how to resolve each situation. The harness never makes a driving decision for it.

\subsection{Operator Guide}
\label{sec:method:agent}

Early experiments showed that the agents lack basic facts about the car and the road: the size of the vehicle, how the controller follows a plan, and certain rules of the road. An operator guide gives them these facts.
Besides the probe interface, the agent receives three documents: this operator guide, the evaluation protocol, and a short driving skill.
The protocol states the rules of a scored run, and the skill summarizes the decision loop in four steps: look, decide, advance, and check the outcome.
The guide is the only driving knowledge the agent receives (reproduced in full, with the prompt, in \autoref{sec:appendix:guide}).
Most of it describes the harness itself: the interface, the vehicle, and the controller, whose behaviour is measured on the Bench2Drive vehicle.
Its driving information falls into two kinds, control and rules, and is ablated in \autoref{sec:exp:ablations}.

\paragraph{Control information.}
\emph{How the controller reads a plan} explains that the car steers toward a single point a few metres along the plan, so waypoints must be 2--3\,m apart and reach 10\,m past the end of the burst.
\emph{You are not a point} warns that distances are measured from the car's centre while its body reaches 2.44\,m ahead, so a ``3\,m gap'' ahead is already contact, and points to the \texttt{clearance} command.

\paragraph{Rules information.}
\emph{Five questions} turn the choice of speed into a procedure asked in order on every decision (slow zone, following, stop line, a possible conflict within 2\,s, a blocked lane to overtake), with the answers opening every justification; they follow the speed caps of the rule-based PDM-Lite expert~\citep{beisswenger2024pdmlite}.
The rest of the guide is practical advice, e.g., yielding to emergency vehicles.

\subsection{Perception Tools}
\label{sec:method:perception}
Driving from cameras is hard mainly because the agent must turn pixels into positions, distances and speeds. We investigate several perception tools, in four configurations that change only the perception, while the loop, the controller and the guide stay unchanged:
\begin{itemize}
    \item \textbf{Cameras only (\cfgCam).} Four RGB cameras, the ego sensors and the sparse route; the agent estimates distances by looking.
    \item \textbf{Depth and segmentation tools (\cfgDepSeg).} Tools that return metric depth and open-vocabulary instance masks from the agent's own cameras. We instantiate them with Depth Pro 2~\citep{hu2026depth} for depth and SAM 3~\citep{carion2025sam3segmentconcepts} for masks.
    \item \textbf{BEV segmentation tool (\cfgBEV).} A tool that returns a bird's-eye-view segmentation of the scene: 3D boxes for road users and obstacles, lane markings and traffic-light states, with a small library for common geometry. We instantiate it with the perception outputs of TransFuser v6~\citep{https://doi.org/10.48550/arxiv.2512.20563}, a driving network trained on CARLA, which sees through its own ring of six cameras; any model with these outputs could take its place. The agent still plans every trajectory itself.
    \item \textbf{Ground truth (\cfgGT), as a reference.} Every actor, lane, light and sign from the simulator: a bound on what the agent achieves when perception is solved and complete (occlusion free).
\end{itemize}
The ground-truth step also gives the agent information beyond perception: the scorer's rules as text, the scenarios ahead, a plan checker and the live score.
The gaps between steps therefore bound the effect of perception rather than isolate it.

\subsection{Isolation}
\label{sec:method:isolation}

Coding agents explore their working directory and could find the route definitions or the scorer's files, so each run is isolated.
Each route is driven by a fresh agent: a new, headless instance of a frontier model, launched inside its vendor command-line harness (Claude Code, Codex or Antigravity) with default settings in an empty working directory.
It sees only a canonical prompt and the documents of \autoref{sec:method:agent}, and its permissions allow only the probe client and the camera images the daemon returns.
It cannot read the route files, the scenario definitions, the scorer's logs or past results, which a pre-flight check confirms before each route, and no agent carries experience from one route to the next.
Its code sandbox is isolated: it can reach no other file and no network address except the perception service of that configuration.
The daemon enforces the access level of the run by refusing any request for ground-truth information, such as the positions of other actors or the score, while on the non-privileged tracks.

\begin{table}[t]
\caption{\textbf{Closed-loop results on Bench2Drive}~\citep{Jia_2024}.
We report success rate \% (SR) and driving score (DS). ``Cam.'' stands for cameras per step,
plus other sensors (L: LiDAR, R: radar).
Results in \textbf{Bold} / \underline{underlined} indicate best / second
best image-only method.
TFv6 (cam.\ only) is TransFuser~v6 without LiDAR, used as \method{}'s BEV tool.}
\label{tab:bench2drive}
\centering\footnotesize
\setlength{\tabcolsep}{3pt}
\begin{tabular}{@{}lcrr@{}}
\toprule
Method & Cam. & DS $\uparrow$ & SR $\uparrow$
\\ \midrule
\rowcolor{gray!10} \multicolumn{4}{l}{\emph{Privileged methods}} \\[2pt]
\rowcolor{gray!10} Think2Drive \citep{Li_2024} & --  & 91.85 & 85.41 \\
\rowcolor{gray!10} LEAD \citep{https://doi.org/10.48550/arxiv.2512.20563} & --  & 96.80 & 96.60 \\
\rowcolor{gray!10} PDM-Lite & --  & 97.02 & 92.27 \\
\midrule
\rowcolor{gray!10} \multicolumn{4}{l}{\emph{With LiDAR or radar input}} \\[2pt]
\rowcolor{gray!10} TF++ w/ {\scriptsize VLAAD-MIL} \citep{https://doi.org/10.48550/arxiv.2603.25946} & 1+L  & 86.97 & 71.97 \\
\rowcolor{gray!10} TFv6 \citep{https://doi.org/10.48550/arxiv.2512.20563} & 1+L+R  & 95.20 & 86.80 \\
\rowcolor{gray!10} BridgeDrive~\citep{liu2026bridgedrive} & 1+L  & 96.34 & 89.25 \\
\midrule
\multicolumn{4}{l}{\emph{Image-only methods}} \\[2pt]
ORION \citep{Fu_2025} & 6  & 77.74 & 54.62 \\
AutoVLA \citep{Zhou_2025} & 1  & 78.84 & 57.73 \\
ORION + GeRo \citep{https://doi.org/10.48550/arxiv.2601.11475} & 6  & 81.90 & 60.10 \\
SimLingo \citep{Renz_2025} & 1 &  85.07 & 67.27 \\
TakeVLA \citep{https://doi.org/10.48550/arxiv.2603.14972} & 1  & 89.72 & 73.73 \\
AnchorVLA \citep{https://doi.org/10.48550/arxiv.2607.03182} & 1  & 89.92 & 77.28 \\
BLUE \citep{Ling_2026} & 1 & 90.58 & 76.18 \\
FIVE-VLA \citep{https://doi.org/10.48550/arxiv.2609.18623} & 1  & 90.95 & 77.27 \\
LinkVLA \citep{https://doi.org/10.48550/arxiv.2603.01441} & 1 & 91.01 & 74.55 \\
TFv6 (cam.\ only) \citep{https://doi.org/10.48550/arxiv.2512.20563} & 6 & 91.60 & -- \\
MCL-VLA \citep{cardiel2026mclvla} & 1 & \underline{92.59} & \underline{80.76} \\
\rowcolor{reinsRow} \method{} w/ Claude Opus 5.5 (ours) & 8 & 82.94 & 56.36 \\
\rowcolor{reinsRow} \method{} w/ GPT-6.2 Sol (ours) & 8 & 87.10 & 69.55 \\
\rowcolor{reinsRow} \method{} w/ Gemini 4 Neon (ours) & 8 & \textbf{94.52} & \textbf{83.18} \\
\bottomrule
\end{tabular}
\end{table}

\begin{table*}[t]
\caption{\textbf{Closed-loop performance on Fail2Drive}~\citep{Gerstenecker_2026}. We report success rate \% (SR), driving score (DS) and harmonic mean (HM). We note as $\Delta$ the relative change (\%) from in-distribution to generalization, in red for a loss and green for a gain. $^\dagger$ denotes methods that use six cameras and $^\ddagger$ eight, unlike other image-only single-view methods.
Results in \textbf{Bold} / \underline{underlined} indicate best / second
best image-only method.}
\label{tab:fail2drive}
\centering\footnotesize\setlength{\tabcolsep}{5pt}
\newcommand{\fdrop}[1]{{\scriptsize\color{red!60!black}#1}}%
\newcommand{\fgain}[1]{{\scriptsize\color{green!45!black}#1}}%
\begin{tabular}{@{}lcccc@{\hspace{\tabcolsep}}rc@{\hspace{\tabcolsep}}rc@{\hspace{\tabcolsep}}r@{}}
\toprule
& \multicolumn{3}{c}{In-distribution} & \multicolumn{6}{c}{Generalization} \\
\cmidrule(lr){2-4}\cmidrule(l){5-10}
Method & DS $\uparrow$ & SR $\uparrow$ & HM $\uparrow$ & DS $\uparrow$ & \multicolumn{1}{c}{{\scriptsize\color{black!55}$\Delta$}} & SR $\uparrow$ & \multicolumn{1}{c}{{\scriptsize\color{black!55}$\Delta$}}
& HM $\uparrow$ & \multicolumn{1}{c}{{\scriptsize\color{black!55}$\Delta$}} \\
\midrule
\rowcolor{gray!10} \multicolumn{10}{l}{\emph{Privileged methods}} \\[2pt]
\rowcolor{gray!10} PlanT~2.0~\citep{https://doi.org/10.48550/arxiv.2511.07292} & 87.8 & 85.0 & 86.4 & 73.3 & \fdrop{$-$16.5} & 58.0 & \fdrop{$-$31.8} & 64.8 & \fdrop{$-$25.0} \\
\rowcolor{gray!10} PDM-Lite~\citep{Gerstenecker_2026} & 95.6 & 97.0 & 96.3 & 94.0 & \fdrop{$-$1.7}  & 95.3 & \fdrop{$-$1.8}  & 94.6 & \fdrop{$-$1.7} \\
\midrule
\rowcolor{gray!10} \multicolumn{10}{l}{\emph{With LiDAR input}} \\[2pt]
\rowcolor{gray!10} TF++~\citep{Jaeger_2023}       & 83.3 & 78.5 & 80.8 & 75.4 & \fdrop{$-$9.5}  & 61.1 & \fdrop{$-$22.2} & 67.5 & \fdrop{$-$16.5} \\
\rowcolor{gray!10} TFv6~\citep{https://doi.org/10.48550/arxiv.2512.20563}         & 90.2 & 93.3 & 91.7 & 79.5 & \fdrop{$-$11.8} & 70.7 & \fdrop{$-$24.3} & 74.8 & \fdrop{$-$18.4} \\
\rowcolor{gray!10} BridgeDrive~\citep{liu2026bridgedrive} & 91.6 & 95.0 & 93.3 & 81.9 & \fdrop{$-$10.5} & 75.0 & \fdrop{$-$21.1} & 78.3 & \fdrop{$-$16.0} \\
\midrule
\multicolumn{10}{l}{\emph{Image-only methods}} \\[2pt]
TCP~\citep{Wu_2022}               & 24.7 & 39.1 & 30.3 & 24.5 & \fdrop{$-$0.8}  & 31.4 & \fdrop{$-$19.7} & 27.5 & \fdrop{$-$9.1} \\
UniAD$^\dagger$~\citep{Hu_2023}           & 47.5 & 36.3 & 41.2 & 44.0 & \fdrop{$-$7.4}  & 27.6 & \fdrop{$-$24.0} & 33.9 & \fdrop{$-$17.6} \\
Orion$^\dagger$~\citep{Fu_2025}           & 53.0 & 52.0 & 52.5 & 51.2 & \fdrop{$-$3.4}  & 46.0 & \fdrop{$-$11.5} & 48.5 & \fdrop{$-$7.7} \\
HiP-AD$^\dagger$~\citep{Tang_2025}        & 74.1 & 70.7 & 72.4 & 67.1 & \fdrop{$-$9.4}  & 56.7 & \fdrop{$-$19.8} & 61.5 & \fdrop{$-$15.1} \\
AlignDrive$^\dagger$~\citep{https://doi.org/10.48550/arxiv.2601.01762} & 74.7 & 75.7 & 75.2 & 68.6 & \fdrop{$-$8.1}  & 62.7 & \fdrop{$-$17.2} & 65.5 & \fdrop{$-$12.9} \\
SimLingo~\citep{Renz_2025}   & 82.6 & 79.3 & 80.9 & 71.7 & \fdrop{$-$13.2} & 55.0 & \fdrop{$-$30.6} & 62.2 & \fdrop{$-$23.1} \\
BLUE~\citep{Ling_2026}               & 85.7 & \underline{84.0} & \underline{84.8} & 73.9 & \fdrop{$-$13.8} & 59.0 & \fdrop{$-$29.8} & 65.6 & \fdrop{$-$22.7} \\
FIVE-VLA~\citep{https://doi.org/10.48550/arxiv.2609.18623}               & 86.0 & 83.7  & \underline{84.8}  & 77.5  & \fdrop{$-$9.9} &  67.0  & \fdrop{$-$20.0} & 71.9 & \fdrop{$-$15.3} \\
SteerVLA~\citep{https://doi.org/10.48550/arxiv.2602.08440}    & 86.3 & 81.0 & 83.6 & 76.5 & \fdrop{$-$11.3} & 61.3 & \fdrop{$-$24.3} & 68.1 & \fdrop{$-$18.5} \\
MCL-VLA~\citep{cardiel2026mclvla} & \underline{86.4} & 83.0 & 84.7 & \underline{78.5} & \fdrop{$-$9.2} & 67.0 & \fdrop{$-$19.3} & 72.3 & \fdrop{$-$14.6} \\
\rowcolor{reinsRow} \method{} w/ Claude Opus 5.5 (ours)$^\ddagger$ & 75.1 & 78.0 & 76.5 & 73.6 & \fdrop{$-$2.0} & \underline{73.0} & \fdrop{$-$6.4} & \underline{73.3} & \fdrop{$-$4.2} \\
\rowcolor{reinsRow} \method{} w/ GPT-6.2 Sol (ours)$^\ddagger$ & 79.5 & 79.0 & 79.2 & 75.9 & \fdrop{$-$4.5} & 69.0 & \fdrop{$-$12.7} & 72.3 & \fdrop{$-$8.8} \\
\rowcolor{reinsRow} \method{} w/ Gemini 4 Neon (ours)$^\ddagger$ & \textbf{86.5} & \textbf{90.0} & \textbf{88.2} & \textbf{86.9} & \fgain{$+$0.5} & \textbf{92.0} & \fgain{$+$2.2} & \textbf{89.4} & \fgain{$+$1.4} \\
\bottomrule
\end{tabular}
\end{table*}

\section{Experiments}
\label{sec:exp}

\subsection{Protocol}
\label{sec:exp:protocol}

\paragraph{Benchmarks.}
All experiments run in closed loop in the CARLA simulator~\citep{https://doi.org/10.48550/arxiv.1711.03938}, with the official scoring of each benchmark.
Bench2Drive~\citep{Jia_2024} consists of 220 short routes, each with one safety-critical scenario.
Fail2Drive~\citep{Gerstenecker_2026} measures generalization: each of its 100 in-distribution routes has a twin that modifies the scenario, e.g., an animal crosses the road instead of a pedestrian.
The driving score (DS, 0 to 100) is the route completion, reduced by a penalty for each infraction, and the success rate (SR) is the share of routes completed without infraction.
Fail2Drive adds a harmonic mean (HM).
Ablations use dev10, a development split of 10 Bench2Drive routes~\citep{https://doi.org/10.48550/arxiv.2503.07656}.
\autoref{app:benchmarks} details the routes, the time budgets and the scoring rules.

\paragraph{Inputs.}
In the main results, the agent receives only the sensor inputs shown in \autoref{fig:method}, those of the CARLA leaderboard SENSORS track: RGB cameras, speedometer, IMU, GNSS, and sparse route waypoints with turn commands.
Without ground truth or the live score, \method{} compares with the sensor-based methods of \autoref{tab:bench2drive} and \autoref{tab:fail2drive}.
It uses the BEV segmentation tool, \cfgBEV{}, with eight cameras per step: the agent's front and back cameras, and the ring of six cameras that TransFuser's perception takes as input.

\paragraph{Models.}
The frontier models drive through \method{} without any driving-specific fine-tuning.
The main results report GPT-6.2 Sol, Gemini 4 Neon, and Claude Opus 5.5; the ablations on dev10 add Sonnet~5 and Haiku~5.5.

\subsection{Main Results}
\label{sec:exp:main}

\paragraph{Frontier models with \method{} drive competitively.}
\autoref{tab:bench2drive} compares \method{} with image-only methods on Bench2Drive.
Earlier attempts to drive with language models fell short of dedicated driving policies (\autoref{sec:related:driving}); through \method{}, frontier agents now drive at their level.
Gemini reaches 94.5 DS, above the best image-only VLA, MCL-VLA (92.6), and the camera-only TransFuser~v6 (91.6); Sol reaches 87.1, above SimLingo, and Opus~5.5 reaches 82.9, above the ORION family.
\autoref{fig:ambulance} shows Gemini yielding to an ambulance on Bench2Drive: its BEV segmentation tool reports the ambulance as an ordinary vehicle, and only the rear camera shows the flashing lights.

\paragraph{Gemini sets a new state-of-the-art on Fail2Drive.}
On the generalization routes of Fail2Drive, \method{} with Gemini reaches a harmonic mean of 89.4 (\autoref{tab:fail2drive}), ahead of every method that drives from sensors.
Only PDM-Lite, a rule-based expert that reads the simulator's ground truth, scores higher.
Gemini is also the only method that does not degrade on the generalization routes: its harmonic mean rises by 1.4\%, while those of the strongest VLAs and LiDAR methods drop by 15 to 23\%.
Opus~5.5 follows with 73.3, ahead of every VLA, and Sol ties the best VLA at 72.3; the two lose 4.2 and 8.8\%, against 14.6\% for the best VLA.
The LiDAR methods start higher in distribution (93.3 and 91.7) but lose their lead on the generalization routes.
A VLA is fine-tuned on the scenarios of CARLA, and what it learns there transfers poorly when a scenario changes, e.g., when an animal crosses instead of a pedestrian.
A frontier agent instead reasons about each situation as it arises, drawing on what it knows of animals, vehicles and how people behave on the road, so a long-tail scenario costs it little.
\autoref{fig:qualitative} shows Sol yielding to a hippo on a generalization route: it names the animal, anticipates that it may cross, and waits until its whole body has left the lane.

\input{figures/qualitative_ambulance}

\subsection{What Limits the Agent}
\label{sec:exp:ablations}

We conduct ablations of \method{} on dev10.

\begin{table}[t]
\caption{\textbf{What the agent needs to know.}
GPT-6.2 Sol on dev10, with the cameras but no perception tools (\cfgCam), or with the ground-truth scene (\cfgGT).
Each indented row adds only the named parts of the guide to the harness description.
Control (waypoints) is the three-line waypoint rule of the control section.}
\label{tab:abl_guide}
\centering\footnotesize
\setlength{\tabcolsep}{4pt}
\begin{tabular}{@{}lcccc@{}}
\toprule
& \multicolumn{2}{c}{\cfgCam} & \multicolumn{2}{c}{\cfgGT} \\
\cmidrule(lr){2-3}\cmidrule(l){4-5}
Guide given to the agent & DS & SR & DS & SR \\
\midrule
Harness only                             & 59.3 & 20 & 55.0 & 20 \\
\quad + five questions                   & 59.3 & 10 & 53.3 & 20 \\
\quad + control (waypoints)              & 79.0 & 60 & 92.7 & 80 \\
\quad + control (full)                   & 86.0 & 70 & 95.3 & 80 \\
\quad + control (full) + five questions  & 74.0 & 50 & 96.0 & 90 \\
\midrule
Full guide and driving skill             & 79.8 & 60 & 99.7 & 90 \\
\bottomrule
\end{tabular}
\end{table}

\input{figures/qualitative}

\paragraph{An agent must know its body.}
A frontier model knows the rules of the road, but not the car it is placed in: how its plans become motion, or how far ahead they must reach.
The operator guide explains this in plain text.
\autoref{tab:abl_guide} strips the guide down to the minimum list of commands for running the evaluation, then adds its parts back separately.
Without the explanations, Sol's driving score drops from 79.8 to 59.3 with the cameras, and halves with the ground-truth scene, from 99.7 to 55.0.
Better perception does not make up for it: given the exact state of the world but no explanation, the agent scores 55.0, less than with cameras alone and the full guide (79.8).

Three lines of text recover most of the loss.
Told only how far apart to place the points of its plan and how far ahead to extend them, the agent climbs back to 79.0, as high as with the full guide, and to 92.7 with perfect perception.
Advice on how to reason about traffic brings nothing on its own (59.3 and 53.3).
The model already has the general knowledge; what it lacks is specific to the body it controls.
A few lines of explanation supply it, which suggests a cheap first step for any embodied agent: describe its body.

\begin{figure}[t]
  \centering
  \pgfplotstableread[col sep=comma]{figures/data/perception_ladder.csv}\ladderdata
  \begin{tikzpicture}
    \begin{axis}[
      reins axis,
      xmin=-0.45, xmax=3.45, ymin=50, ymax=104,
      xtick={0,1,2,3},
      xticklabels={{\cfgCam\\cameras only}, {\cfgDepSeg\\depth, segm.}, {\cfgBEV\\BEV segm.}, {\cfgGT\\ground truth}},
      xticklabel style={align=center, font=\tiny},
      ylabel={dev10 mean DS},
      legend style={at={(0.5,-0.3)}, anchor=north, legend columns=3},
    ]
      \fill[reinsGrid, opacity=0.6] (axis cs:2.5,50) rectangle (axis cs:3.45,104);
      \addplot[reference, dotted, domain=-0.45:3.45, samples=2] {61.8};
      \node[font=\tiny, text=reinsRef, anchor=south east] at (axis cs:3.4,61.8) {BEV segmentation + scripted rules};
      \addplot[sol] table[x=step, y=sol] {\ladderdata};
      \addplot[gemini] table[x=step, y=gemini] {\ladderdata};
      \addplot[opus] table[x=step, y=opus] {\ladderdata};
      \legend{GPT-6.2 Sol, Gemini 4 Neon, Opus 5.5}
    \end{axis}
  \end{tikzpicture}
  \caption{\textbf{Driving score as perception improves.}
  Mean DS on dev10, from the cameras alone to the ground-truth scene.
  Dotted: fixed rules on the BEV segmentation (61.8). Shaded: the privileged ground-truth scene, not allowed on the SENSORS track.}
  \label{fig:perception_ladder}
\end{figure}
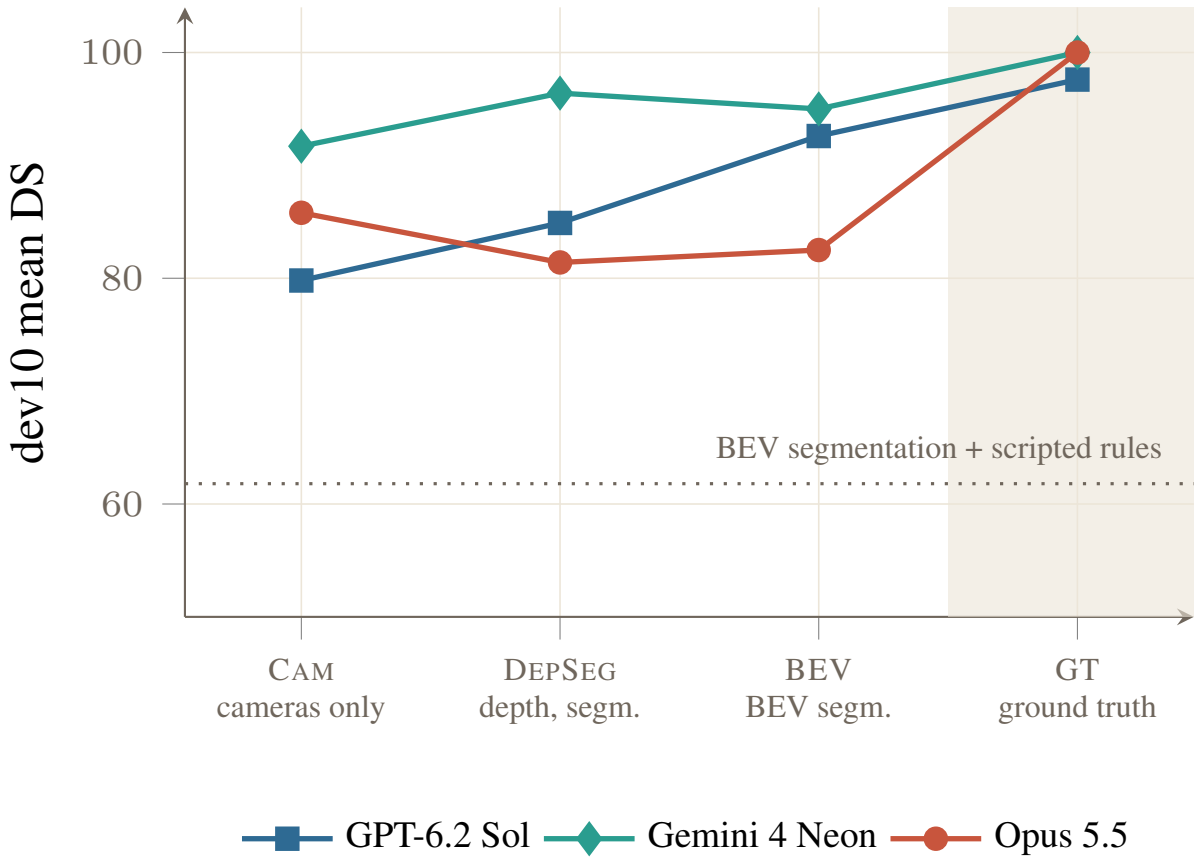

\paragraph{With the guide, perception is the bottleneck.}
Given the simulator's ground-truth scene, the rightmost step of \autoref{fig:perception_ladder} (\cfgGT), every frontier model drives dev10 almost perfectly: reasoning about traffic and planning are within their reach.
From the cameras alone, the leftmost step (\cfgCam), Sol, Opus~5.5 and Gemini lose 18, 14 and 8 DS: what they struggle with is perception.
The ground-truth step also adds a plan check and the live score, so it only bounds what better perception can recover.
Better perception tools close part of this gap for Sol (from 79.8 to 84.9 and 92.6 DS) and Gemini (from 91.7 to 96.4 and 95.0), but not measurably for Opus~5.5 (85.8 from the cameras, 81 to 83 with the tools).
\cfgDepSeg{} gives the agent metric depth and instance masks from tools that see only the cameras, Depth~Pro~2 and SAM~3, and still leaves it to turn pixels into objects.
\cfgBEV{} instead provides the objects: a BEV segmentation tool trained for driving, here TransFuser, detects road users as 3D boxes.
Across the three models, the two tools end up roughly level: with either, Sol and Gemini reach 85 to 96 DS and Opus~5.5 about 82, differences within the noise of a single attempt per route (\autoref{tab:abl_harness}).
Perception alone does not drive, however: fixed rules on the BEV segmentation reach only 61.8 DS (\autoref{app:reference}).

\begin{table}[t]
\caption{\textbf{Driving and spending across models.}
All models on Bench2Drive's dev10 with \cfgDepSeg{} perception.
We report, per decision, the number of camera images opened (Images / dec.) and scripts run (Scripts / dec.).
Time is the wall-clock time from the end of one plan to the next command, tool calls included.
Counts and times are medians, tokens are means.
$^{\dagger}$Counts and tokens over 8 routes.
$^{\ddagger}$Prompt spells out the command form.}
\label{tab:turns_main}
\centering\footnotesize
\setlength{\tabcolsep}{1.6pt}
\begin{tabular}{@{}lcccccc@{}}
\toprule
Model & DS & Decisions & Time & Images & Scripts & Tokens \\
      &    & / route   & / dec. & / dec. & / dec.  & / route \\
\midrule
GPT-6.2 Sol             & 84.9 & 24 & 7\,s & 3.2 & 0.2 & 2.4M \\
Gemini 4 Neon           & 96.4 & 20.5 & 41\,s & 2.7 & 1.1 & 15.5M \\
Claude Opus 5.5$^{\dagger}$ & 81.4 & 40 & 19\,s & 1.7 & 0.9 & 18.4M \\
Claude Sonnet 5         & 44.5 & 31 & 15\,s & 1.7 & 0.3 & 11.2M \\
Claude Haiku 5.5$^{\ddagger}$ & 38.8 & 28 & 9\,s & 1.6 & 0.1 & 9.0M \\
\bottomrule
\end{tabular}
\end{table}

\paragraph{Using \method{} takes a capable model.}
In~\autoref{tab:turns_main}, we report the driving scores of agents on Bench2Drive's dev10, alongside their scripting and camera image use per decision and their time and token spending.
With the same tools, Opus~5.5 reaches 81.4 DS, while Sonnet~5 and Haiku~5.5 stay below 45.
The smaller models spend about half the tokens, but rarely build the code they lack: they run 0.3 and 0.1 scripts per decision, against 0.9 for Opus.
Sol takes another route: it scripts little (0.2 scripts per decision), looks at the cameras more often (3.2 images per decision against 1.6 to 2.7 for other agents), and is by far the most frugal, at 2.4 million tokens per route, against 15.5 and 18.4M for Gemini 4 Neon and Claude Opus 5.5 respectively. An in-depth analysis regarding the use of tools, including perception tools, by each agent, is provided in~\autoref{sec:appendix:analysis}.

\section{Lessons for embodied agents}
\label{sec:lessons}

\paragraph{Explain the body.}
A frontier agent knows how to drive, but not how its car moves: a few lines on the controller matter more than perfect perception (\autoref{sec:exp:ablations}).
Even with the full guide, Sol and Gemini sway 35 to 48\,cm around their own path, against 22\,cm for a scripted driver with the same controller (\autoref{app:sway_tokens}).
Specific procedures, such as yielding to an emergency vehicle, change behavior where general traffic advice does not, and are best added one at a time (\autoref{app:minimal_guide}).
As in the warm-up of \citet{ramabadran2026drivingbench}, the agent could first explore the controller in a sandbox.

\paragraph{Perception helps, but by how much is open.}
With the ground-truth scene, every agent drives almost perfectly (\autoref{sec:exp:ablations}), but dev10 is too noisy to rank the perception tools in between.
What the agents do with images is still telling: they look at the cameras to check a tool's output, and fall back on the tool when they cannot see.
Frontier vision improves quickly, and whether perception tools remain worth their engineering each new model will decide again.

\paragraph{Let the agent write code.}
With a code tool, the agent builds what the harness does not give it: scripts that find objects, magnify part of an image, turn a pixel into meters or read a traffic light.
This ability separates the models that can use \method{} from those that cannot.
Opus~5.5 runs about one script per decision, while Sonnet~5 and Haiku~5.5 rarely write one and stay below 45 DS with the same tools (\autoref{tab:turns_main}).
Code also adapts the agent to the harness it is given: blind, Gemini tabulated the BEV segmentation's boxes and drew them as a character map of the scene (\autoref{app:no_pixels}).
A harness for a frontier agent can therefore stay small, and let the agent write the glue between its tools and its task.

\paragraph{Pause the world while the agent thinks.}
Our simulator waits while the agent reasons, which makes a frontier agent usable in a dynamic task whatever its latency.
The agent also chooses how long each plan runs: a median of 20 to 23 ticks, about one second at 20\,Hz (\autoref{tab:turns}), for 20 to 40 decisions per route (\autoref{tab:turns_main}).
It thus trades attention against cost, as a human driver does between a quiet road and a busy junction.

\section{Limitations and perspectives}
\label{sec:limitations}

\paragraph{Harder benchmarks.}
The short scenario closed-loop driving benchmarks of Bench2Drive and Fail2Drive are approaching saturation.
Gemini's performance does not even drop on the long-tail scenarios of Fail2Drive, where it sets a new state-of-the-art. 
A clear next step for the community is to focus on the more challenging Town13 Val and LongTestv2~\citep{https://doi.org/10.48550/arxiv.2512.20563} benchmarks, with Town13 completely excluded from training. Further, we encourage the creation of new, ultra long-tail benchmarks using the new capabilities of CARLA 1.0 in order to fully test the limits of generalization of frontier models.
Benchmarks should also measure how a car drives: the driving score ignores weaving within the lane, where the agents trail a scripted driver. Existing comfort metrics are a first step.

\paragraph{Compute.}
Driving with a frontier agent is slow and expensive.
Much of this cost is not intrinsic to driving: 96 to 98\% of the tokens re-read the observations and tool outputs of all previous decisions, while a decision needs only the latest observation and a short memory (\autoref{app:sway_tokens}).
There are clear ``low-hanging fruit'' improvements to the \method{} harness to drastically improve token efficiency, but real-time driving remains orders of magnitude away.
Further, moving away from the vendor harness and designing fully custom driving harnesses is a clear avenue for improvement.

\paragraph{Towards a vehicle.}
A frontier agent cannot yet run in a car: it needs a datacenter and minutes per route.
Two paths lead towards one.
First, the agent can support on-board driving models: its drives and justifications show how to handle rare scenarios, and it can find and label the situations where an on-board policy fails.
Second, it can act as a slow planner above a fast policy, stepping in when the policy flags a situation as unfamiliar; in \method{}, the agent already chooses how long each plan runs.

\subsection*{Acknowledgements}
We thank Kashyap Chitta and Long Nguyen for helpful discussions.
This work was granted access to the HPC resources of IDRIS under the allocation A0201016203 made by GENCI.

\subsection*{Reproducibility statement}
We release the code for the reproduction of the experiments of this paper under open source license. The models used in this paper are accessed through proprietary API for which availability is not the responsibility of the authors.

\bibliography{references}
\bibliographystyle{icml2027}

\newpage
\appendix
\onecolumn
\section{Appendix}
\label{sec:appendix}

\subsection{\texorpdfstring{Benchmarks and metrics}{Benchmarks and metrics}}
\label{app:benchmarks}

\paragraph{Routes.}
Both benchmarks run on CARLA 0.9.15, and the other road users are controlled by the simulator's traffic manager with a fixed random seed.
The 220 routes of Bench2Drive cover 44 scenario types, five routes each.
The 100 pairs of Fail2Drive cover 17 scenario types on a single large map, Town13, and run on the benchmark's own build of CARLA, which adds the objects and animals that the generalization routes need.
\autoref{tab:benchmarks} lists where the rules of the two benchmarks differ.

\begin{table}[!ht]
\caption{\textbf{Rules of the two benchmarks.}
Official settings of each leaderboard, used unchanged.
Both also end a route when the car is more than 30\,m away from it.}
\label{tab:benchmarks}
\centering\footnotesize
\begin{tabular}{@{}lcc@{}}
\toprule
& Bench2Drive & Fail2Drive \\
\midrule
Routes                         & 220 & 100 pairs \\
Scenario types                 & 44 & 17 \\
Time budget (simulated)        & 200\,s & 300\,s, extended as the car advances \\
Route ends if blocked for      & 60\,s & 180\,s \\
Route points given to the agent & at most 50\,m apart & at most 200\,m apart \\
Slow driving lowers DS         & no & yes \\
Ignored by SR                  & slow driving & slow driving, leaving the lanes \\
\bottomrule
\end{tabular}
\end{table}

\paragraph{Driving score.}
The score of a route is the percentage of the route completed, multiplied by one factor per infraction: 0.5 for a collision with a pedestrian, 0.6 with a vehicle and 0.65 with the layout, 0.7 for running a red light, for not yielding to an emergency vehicle and for failing to clear the scenario in time, and 0.8 for running a stop sign.
Distance driven outside the route's lanes does not count as completed.
DS is the mean over routes.

\paragraph{Success rate.}
A route succeeds if it is completed without any infraction.
Both benchmarks ignore driving slower than the surrounding traffic, and Fail2Drive also ignores leaving the route's lanes.
On Fail2Drive, HM is the harmonic mean of DS and SR, computed separately on the in-distribution and the generalization routes.

\subsection{Prompt and operator guide}
\label{sec:appendix:guide}

The prompt and the operator guide below are reproduced exactly as GPT-6.2 Sol received them on dev10 route 25381, with the BEV segmentation tool.
The prompt names the session's track and tools and points to the sections of the guide that apply; the guide itself is a single document shared by all configurations.
Typographic characters (dashes, section signs, arrows) are shown in ASCII.
Section 8a of the guide documents a \texttt{drive} command that hands control to a learned policy (SimLingo); we used it only for testing, and it is disabled in every reported run.

\paragraph{Prompt.}
\begin{lstlisting}[style=agentdoc]
You are the driver in a CARLA Bench2Drive benchmark run on the sensors track. A probe session for
one route is already running and paused, waiting for your commands.

Send commands with carla.probe, one command per tool call. Use its arguments object for command
parameters. Camera and BEV commands return image paths; open them with carla.read. Every driving
command must include why saying what you observed and why this command follows from it; it is logged
for review. Use only the carla tools.

Before your first command, read driving_loop (skip its section 1 "Launch": the session is already
up; also skip the summarize step in section 4), then driving_guide and protocol with carla.read, and
follow them. Map shell and file-reading examples in those documents to the carla tools.

Drive the route until an advance returns route_end. If the daemon closes the connection without a
reply, stop and report an unknown outcome. Then reply with a short account of the drive.
Write that account as a debrief for the people improving this harness and for future drivers, under
exactly these headings, concrete (numbers, commands, moments) and under 450 words:
## Outcome (the result you believe you got, and anything scored against you)
## What worked
## What did not work (mistakes, near misses, wasted time)
## Surprises (anything about the car, controller, daemon, tools or scenario that differed from what
the guide or the replies led you to expect)
## What would have helped (information, tools or guide changes; general lessons, not route tactics)
## One-line lesson

This session has the code tool (driving_guide Sec. 8b). Write Python files with carla.write_script
and execute them with carla.run_script, using paths relative to your private code directory.
A script may read the frames a percept returns and the camera model at <frames_dir>/../cameras.json.
Use it for anything measurable: distances, gaps, clearances.
Open script-generated PNG and JPEG files in your private code directory with carla.read.
Your scripts may also call the perception service at http://127.0.0.1:8898 (metric depth and
segmentation from a camera image; OPERATOR_GUIDE.md Sec. 8c).
A perception library is already installed at lib: read its README.md before driving.
This session also runs TransFuser v6 perception: lib/scene.py (see the README) gives road users as
boxes and a bird's-eye map of road, lane markings and traffic lights.
\end{lstlisting}

\paragraph{Operator guide.}
\begin{lstlisting}[style=agentdoc]
# Operator guide: driving a probe session

How to launch a session, read the scene, and drive a route well. It is scenario-agnostic on
purpose: discover each scenario from live state.

## 1. The model of the world

- One session = one route. The leaderboard runs CARLA synchronously at **20 Hz**
  (1 tick = 0.05 s).
- The sim is **frozen whenever no time-advancing command is pending**, so deliberation is free.
- A route has a hard budget of **4000 ticks (200 s driven)**; `status.ticks_left` counts down.
  (Where `ticks_left` comes back `null` the benchmark has no tick cap and the route ends on its own
  timeout; drive as if the budget applied anyway.)
  The leaderboard also fails the route if the ego is **blocked for 60 s**, **deviates from the
  route** by more than 30 m, or trips a scenario timeout.
- You are the only driver. At launch the ego is in `hold` mode (braking) and stays there until you
  command something.

## 2. Launch and connect

```bash
source scripts/env.sh
ACCESS=sensors bash scripts/run_session.sh 2091 &     # or ACCESS=privileged
python -m reins.client --wait 600 status        # returns once CARLA + the route have loaded (1-3 min)
```

The client defaults to `127.0.0.1:8790` (`$CARLA_PROBE_ADDR` or a leading `HOST:PORT` argument
overrides it). Syntax: `python -m reins.client CMD key=value ...`, with values parsed as
JSON. `repl` opens an interactive prompt. `help` lists every command for the session's access level.

If an advance outlasts your shell timeout, **the daemon finishes it anyway**. Reconnect and run
`status`; do not re-issue the advance.

## 3. Access levels

`status.access` tells you which one you are in. The daemon enforces it: a refused request returns
`ok: false` and changes nothing.

| | **sensors** (Bench2Drive-eligible) | **privileged** |
|---|---|---|
| scene | cameras only | actors, parked cars, lanes, traffic lights + stop lines, stop signs |
| ego | speed, IMU, GNSS, pose estimated from GNSS + compass (~0.5 m noise) | ground-truth pose, speed limit |
| route | leaderboard's sparse GPS plan: route points ahead, next turn command, progress | dense route, same fields |
| feedback | none: no score, collisions or infractions | live score, `new_infractions`, collision contacts |
| `render_bev` | navigation map: route, route points, your plan | full scene |
| refused | `get_score`, `run_until_event collision/infraction`, `stop_on_collision` | nothing |

A third level, **dense**, is the sensors column exactly, plus ground-truth depth and segmentation
arrays for every camera in each `percept` (Sec. 8d). It refuses what sensors refuses.

## 4. Commands

Every reply carries `status`. An advancing command replies once, when the sim pauses again, with
`result.reason` and `ticks_advanced` (privileged sessions add `collisions_during` and
`new_infractions`). Items marked \* are privileged-only.

**Every driving command** (`apply_plan`, `set_control`, `drive`, `hold`, `tick`, `run_until_frame`,
`run_until_event`, `shutdown`) **must include `why="..."`**: what you observed and why this command
follows from it, in a sentence or two. A command without one is refused (`ok: false`) and changes
nothing. Each accepted command is logged with its justification and outcome, so decisions can be
reviewed against the scene after the run. Write the reason you actually acted on.

| command | args | effect |
|---|---|---|
| `status` | | step, `ticks_left`, access, mode, speed, last control, route progress (+ speed limit, collision contacts and live score when privileged) |
| `get_state` | | everything the access level allows |
| `get_score`\* | | live DS / RC / IS estimate plus every infraction event |
| `percept` | `cams?` `k?` | **the per-decision view, and the only one.** Privileged: lane, route, relevant lights / stop signs, `k` nearest actors and parked cars. Sensors: ego status and route. Both: `frames_dir` plus a `files` name from **every** camera for this tick -- open `<frames_dir>/<name>`. `percept=true` on a driving command returns the next one in the reply that reports the outcome, so a decision costs one round trip |
| `clearance` | `points` `waypoints?` | how close your **body** comes to points you believe are at ego-frame `[[fwd,left],...]`: now, and over a path (the one given, else the plan in flight). Also `points=` on `percept`, in the same round trip as looking |
| `render_bev` | | PNG path (contents per Sec. 3) |
| `dump_frame` | | state.json + cameras + bev.png into `frames/frame_<step>/` |
| `apply_plan` | `waypoints` `ticks` `target_speed?` `stop_on_collision?`\* | **primary driving primitive**: PID-track ego-frame waypoints for `ticks` |
| `set_control` | `steer` `throttle` `brake` `ticks` `stop_on_collision?`\* | raw control (steer + = right) |
| `drive` | `text` `ticks` `mode?` `stop_on_collision?`\* | **when the session has the learned policy on (Sec. 7a):** tell the policy what you see and what to do; it drives for `ticks`. Refused otherwise |
| `hold` | `ticks?` | brake; with `ticks`, also advance |
| `tick` | `n` `stop_on_collision?`\* | advance in the current mode |
| `run_until_frame` | `frame` | advance until `step >= frame` |
| `run_until_event` | `event` `max_ticks?` | `stopped` \| `plan_done` \| `collision`\* \| `infraction`\* |
| `record` | `on` `every?` | log camera frames to `camera_log/` (then `tools/make_video.py`) |
| `shutdown` | | abort the route (scored as an agent failure) |

## 5. Frames: read this first

- **Ego frame: `fwd` = metres ahead, `left` = metres to the LEFT.** `percept`, the `ego` blocks,
  `nav.route_points_ego`, `render_bev` (forward is up) and `apply_plan` waypoints all use it. A
  positive `left` is on your left **regardless of world heading**. Reason in this frame, never in
  world compass directions.
- Privileged actor fields: `v_fwd < 0` means the actor is coming toward you; `v_left > 0` means it is
  moving toward your left. `yaw_rel_deg` is its heading relative to yours (+ = turned left, +-180 =
  oncoming).
- The raw `loc` / `rot` / `velocity` / `pose_estimate` fields are **CARLA world**, which is
  **left-handed** (+y is to the right of +x, and yaw increases clockwise). If you ever convert by
  hand: `fwd = dx.cos(yaw) + dy.sin(yaw)`, `left = dx.sin(yaw) - dy.cos(yaw)`. Prefer the ego-frame
  fields.

### 5.1 You are not a point

Every ego-frame distance in a reply -- `route_points_ego`, an actor's `fwd`/`left`, a plan waypoint
-- is measured from the ego **origin**. Your bodywork is not there. On the Bench2Drive hero it
reaches **2.44 m ahead of the origin, 2.45 m behind, and 0.92 m to each side** (`get_state` ->
`ego_body`, from `config.yaml`). `CAM_FRONT` is **not** at the bumper: it is mounted at x = **-1.5 m**
(1.5 m *behind* the origin, about 3.9 m behind your front bumper) and 2.0 m up (`get_state` ->
`ego_body.cameras` has every mount). A distance you measure from a `CAM_FRONT` image is from the
camera: subtract ~3.9 m to get the gap to your front bumper. Anything about 4 m from the camera is
already touching you.

This matters more than it sounds. Two cars touch when their centres reach the sum of their
half-extents: roughly **4.8 m nose to nose and 2.0 m flank to flank**. A "3 m gap" ahead is not a
gap. Measured over a whole corpus, the single largest cause of lost score was committing to a
manoeuvre with a stated margin of half a metre to two metres -- margins that were already contact.

So: **a distance is not a clearance until you subtract your own extent on that side.** Rather than
do that arithmetic in your head, hand the daemon the points you believe are there:

```
clearance points=[[3.0, -1.2], [8.0, 0.4]]
clearance points=[[3.0, -1.2]] waypoints=[[4,0],[8,4]]     # ...and over a candidate path
percept points=[[3.0, -1.2]]                               # ...in the same round trip as looking
```

It answers from your own estimates and your own dimensions -- it cannot see anything you cannot --
and returns `now_m` (clearance at your current pose) and `along_plan.min_m` (the closest your body
comes while following the path). **Negative means you drive through it.** The sweep rotates the
whole rectangle along the path, so it catches the case that pure forward reasoning misses: a rear
corner swinging into something your nose has already cleared. `swept.corridor_width_m` says how
much road the manoeuvre actually needs, which is more than the width of the car whenever it bends.

Two caveats. The path checked is the one you asked for, not the one the controller will track --
it aims at a single lookahead point and lags by roughly 0.2 m -- so keep margin beyond zero. And
the points are *your* estimates: the answer is only as good as they are.

## 6. The drive loop

Look, plan, advance, **repeat**. All three, every decision. The loop is the technique; everything
in Sec. 7 only decides how well one turn of it goes.

```
percept                                                            # the first look
apply_plan waypoints=[...] target_speed=6 ticks=20 percept=true why="..."
apply_plan waypoints=[...] target_speed=6 ticks=20 percept=true why="..."
...
```

- **Look on every decision, not once per route.** `percept=true` on the driving command returns the
  next look inside the same reply that reports the advance, so looking costs no extra round trip and
  no extra command. Nothing watches the road between your commands: there is no autopilot, no
  collision warning, and on the sensors track no feedback of any kind. A plan issued from a picture
  taken thirty seconds ago is a guess about a scene that has moved.
- **Open the images the percept names.** The reply carries *paths*, not pixels: an image you did
  not open is an image you did not see. `CAM_FRONT` every decision; the side cameras at junctions,
  merges and anything crossing; `CAM_BACK` about once a second.
- **The route is not the scene.** `nav.route_points_ego` tells you where the road goes, and it says
  exactly the same thing whether the lane ahead is empty or has a stopped truck in it. Driving on
  route points alone tracks the route accurately into whatever is standing on it.
- **Read the reply before the next plan.** `result.reason` says why the advance ended (`ticks` for
  a completed `apply_plan` burst, or `stopped` / `plan_done` / `max_ticks` for a `run_until_event`,
  `route_end` at the finish). `status` carries speed, route progress and `ticks_left`, and
  **`status.plan_done: true` means the plan ran out before the burst did** -- the ego spent the rest
  of it braking, so the plan was too short (Sec. 7).

## 6a. The five questions: how to choose the speed

Your `target_speed` is not a judgment call; it is the answer to five questions, asked in this
order on every decision, from the percept you just opened. **Write the answers at the start of
`why=`** as `Q1:n Q2:y Q3:n Q4:n Q5:n`, then your reasoning. The answers are how your decisions
are reviewed afterwards, so answer what you actually see.

- **Q1 - Slow zone.** Am I on an urban street and in, or within ~30 m of, an intersection?
  Yes: cap `target_speed` at **7 m/s**.
- **Q2 - Follow.** Is there a vehicle or a cyclist *ahead in my lane, going my way*, close enough
  (< 4 m + 0.25 x my speed, plus your estimation margin) or slow enough that I should ease off to
  hold the gap? Parked, broken-down or blocking vehicles are not followed; they are Q5.
  Yes: `target_speed` = its speed, or lower until the gap is safe.
- **Q3 - Stop line.** Does a red or amber light for *my* lane (Sec. 9), or a stop sign I have not yet
  stopped at, require me to stop at a line ahead? Yes: plan to the line with `target_speed=0`.
  A stop sign is done only after >= 1.5 s below 0.1 m/s within 3 m of the line; you keep that
  memory across looks, nothing does it for you.
- **Q4 - Path conflict.** If I keep driving my route at the intended speed for the next 2 s, will
  I hit or come close to *anything*: a crossing, merging, oncoming or pulling-out car, an opening
  door, a pedestrian or a crossing cyclist (including one moving toward my path further ahead), a
  cone or debris? A car in the lane I am merging into counts. Yes: **stop now** (`target_speed=0`,
  or `hold`). `clearance` on your plan (Sec. 5) turns the distances you estimate into body clearances.
- **Q5 - Overtake.** Is my lane blocked by a stationary obstacle, and is the oncoming lane clear
  for ~64 m? Yes: commit -- `target_speed` up to **11 m/s**, Q1-Q3 no longer apply, **Q4 still
  applies on every decision** until you are back in your lane. Blocked but not clear: wait behind it.

**Combine:** Q5 -> overtake unless Q4 . else Q4 or Q3 -> stop . else Q2 -> follow . else Q1 ->
<= 7 m/s . else the speed limit (a posted sign; otherwise 10 m/s).

**Then decide how long before you look again.** Any yes to Q2-Q4 means `ticks <= 20`; only an
all-no answer licenses a long burst.

## 7. Driving with `apply_plan`

`waypoints = [[fwd, left], ...]`, at least 2 points, in the CURRENT ego frame. The plan is pinned to
the world when issued, so later ticks track the same path as the ego moves along it.

**What the controller actually reads.** Each tick it starts from the waypoint nearest the ego, walks
forward along the plan, and steers at the single point it finds **L metres along**, interpolated
between the two waypoints that bracket it. L grows with speed: ~2.9 m at 1 m/s, 4.8 m at 3 m/s,
7.8 m at 6 m/s, and it caps at 10.5 m above ~8.8 m/s. **Nothing beyond L steers the car.** A plan
reaching 40 m is not read 40 m ahead; the far end only decides when the plan runs out.

So a plan has exactly two jobs: be *accurate* where the steering reads, and be *long enough* to
outlive the burst.

- **Space the points 2-3 m apart over at least the first 10 m.** A segment is the resolution of your
  steering: with points 5 m apart the controller aims at a straight line drawn across the curve you
  meant. And because the walk starts at the *nearest* waypoint, which is behind you about half the
  time, up to half your spacing is spent walking backwards before any of L counts forward -- coarse
  spacing quietly shortens the lookahead as well as blunting it.
- **Reach ~ burst distance + 10 m.** The burst covers `target_speed x ticks x 0.05` metres; add the
  lookahead so the steering still has path in front of it on the last tick. At 6 m/s for 20 ticks
  that is 6 + 10 ~ 16 m, which at 2.5 m spacing is 6-7 points. Reaching much farther buys nothing:
  you will replace the plan within a second anyway, and spreading the same points over more distance
  is exactly how the near geometry gets blunted.
- **When the plan runs out** -- its last point is behind you, or within 1.5 m -- `plan_done` fires and
  the ego **brakes for the whole remainder of the burst**, however many ticks are left. Size the
  reach so this never happens mid-burst; `status.plan_done` in the reply tells you when it did.
  Points beyond ~12 m may be spaced as widely as you like: nothing steers by them.
- **Always pass `target_speed`** (m/s). Without it the controller reads the speed off your spacing
  (mean spacing / `plan_interval_s`, 0.5 s), so the close spacing above would command a crawl, and
  the implied speed would drift as the plan is consumed. `target_speed=0` brakes to a stop.
- **Straight ahead is not "stay in the lane".** A plan of points with `left = 0` freezes the lateral
  offset you have *right now*: half a metre off centre, and it holds you half a metre off centre for
  the whole burst. Put the points where the car should be, not where it already is.
- **Anchor the geometry to something real.** Hand-drawn curves drift through sharp turns, so build
  the near points from the lane (privileged `lane.*`, or the lane markings you can see on camera)
  and the far ones from `nav.route_points_ego`. A route point 40 m out tells you where you are
  going; it tells you nothing about where the road is in the next 10 m.
- **Burst length:** 20-40 ticks (1-2 s) on open road, 5-15 near other road users.
- **Don't crawl.** Driving far below the traffic around you is a scored infraction in its own
  right, and it also shrinks L: at 1 m/s the controller steers at a point under 3 m away and
  follows every wobble in your first two waypoints. Pick a speed you can justify and hold it.

## 8. Driving on the sensors track

- **The scene exists only in the cameras** -- which is why Sec. 6's look-every-decision rule is not
  advice here but the whole of your perception.
- **Your lane estimate is noisy; your steering should not be.** From cameras, where you think the
  lane centre is moves by tens of centimetres from one look to the next even when the car has not
  moved. Re-aiming every plan at the latest estimate makes the car weave: each correction is an S
  (turn in, then straighten), and the next estimate starts another. Keep your lateral target unless
  the estimate has moved by more than ~0.3 m, or has stayed off by the same amount for two looks in a
  row, and spread a correction over distance: roughly 15 m of travel per 0.5 m of shift. Sec. 7's "put
  the points where the car should be" still holds; this is about not chasing noise while doing it.
- **Distances from images.** Open the `camera_model` path returned by `percept` for the camera mounts
  and intrinsics at each output resolution. Match the camera and image type you opened, such as
  `jpg` for `CAM_FRONT.jpg` or `full_jpg` for `CAM_FRONT_full.jpg`. With focal length `fy` in pixels,
  an object of assumed height H metres spanning h pixels is approximately `fy*H/h` metres away
  along the optical axis. Treat the range as an estimate, especially when the object is partly visible.
- **Closing speed** comes from the change in estimated distance to the same object divided by the
  change in `status.sim_time`. To estimate its movement relative to the road, account for your own
  translation and heading change using the sensor pose estimate. Treat uncertain associations as
  unknown and take another look before committing to a gap.
- **Route points are approximate.** The plan is sparse, so the polyline between route waypoints
  cuts corners, and the pose estimate carries ~0.5 m GNSS noise. Use `nav.route_points_ego` and
  `next_command` for *where* to go, and the visible lane for *exactly where* to drive -- which is
  also what Sec. 7's near waypoints need.
- **No speed limit and no feedback.** Read speed signs; otherwise drive with surrounding traffic.
  Nothing tells you about a collision or infraction. A sharp negative `accel_fwd_mps2` spike that
  you did not command is a strong hint that you hit something.
- **Traffic lights and stop signs**: find them on camera, and stop at the stop line on your side of
  the junction.

## 8a. Driving with `drive`: the learned policy

Some sessions run with a learned driving policy (SimLingo, a vision-language-action model). Its
`status` shows `vla` while it is in charge, and `help` lists `drive`; when the policy is off,
`drive` is refused and nothing else changes. With it on, **`percept` returns `CAM_FRONT` only**:
the policy sees exactly that camera, and you must reason from the same image it does.

The policy gets one front image, your speed, two points of the route, and **your sentence**. It
then steers and controls speed at every tick for `ticks`, on its own perception, until you speak
again. So you are the supervisor: you look, you decide what the situation is and what to do, you
say it, and the policy executes between your decisions, reacting to what happens in between.

- `mode=commentary` (default): **a description of the situation and the action**, in the
  policy's own phrasebook below. This is what it was trained to say to itself before acting.
- `mode=instruction`: **an order** it was trained to obey even against the route: a lane change,
  a speed, a stop, pulling into a parking lane. `mode=safety` is the same order, but the policy may
  refuse one it considers unsafe (its reply then says so in `language`).
- `mode=plain`: no text; the policy alone. Use it when you have nothing to add.

**Speak the phrasebook.** The policy was trained on templated sentences; free prose is outside
its experience. A commentary is two sentences, *manoeuvre* then *speed*:

| manoeuvre | speed |
|---|---|
| `Follow the route.` | `Accelerate to drive with the target speed.` |
| `Turn left.` / `Turn right.` | `Maintain your current speed.` / `Maintain the reduced speed.` |
| `Prepare to do a lane change.` | `Decelerate to stay behind the car in 12 meters.` |
| `Stay on your current lane to go around the construction site.` | `Accelerate to follow the car in 20 meters.` |
| `Stay on your current lane to give way to the emergency vehicle.` | `Remain stopped to stay behind the car.` / `Stop now to stay behind the car.` |
| `Stay on your current lane to overtake the bikes on your lane.` | `Decelerate because the traffic light is red.` / `Accelerate because the traffic light is green.` |
| `Steer clear of the parked vehicle.` / `Avoid the accident on your lane.` | `Decelerate to drive through the junction.` / `Accelerate to drive through the junction.` |
| `Return to your original route after avoiding the obstacle.` | `Wait for a gap in the traffic before changing lanes.` |
| `Avoid the vehicle that is opening its door.` | `Decelerate due to the pedestrian in 8 meters.` |

`<OBJECT>` is a plain noun (`car`, `truck`, `bike`, `pedestrian`, `traffic light`, `stop sign`),
`<DISTANCE>` is `N meters`. Instructions are shorter: `Change one lane to the left.`, `Slow down.`,
`Accelerate.`, `Stop.`, `Drive at 5 m/s.`, `Change to the parking lane on the right.`,
`Turn left at the next intersection.`

**What it will and will not do for you.** It holds the lane and follows the route by itself, and
it brakes for what it sees in front. It does *not* see behind or beside you, it does not know the
scenario, and a sentence telling it to accelerate overrides its own caution: told "Accelerate to
drive with the target speed" at a red light, it accelerates. Say what is true. Use `ticks` of
10-40 and look again; the reply's `result.vla` reports what it said back (`language`), the speed
it chose (`desired_speed_mps`) and how many times it was queried.

## 8b. The code tool

Some sessions give you a code tool (the prompt says so). You write Python files into your code
dir with Write / Edit, and run one per Bash call with `python -m reins.code_runner FILE.py
[args]`. A script sees `numpy` and `cv2`, may read the frames a `percept` returns and
`<frames_dir>/../cameras.json`, and may write only inside your code dir. Everything else is refused
with `code tool: denied`. It cannot send probe commands: driving stays a decision you make and
justify. Output is truncated, so print numbers, not arrays.

**What it is for: measuring instead of eyeballing.** Most collisions on this benchmark are not
missed objects but misjudged margins (Sec. 5.1): the driver sees the car and gets the gap wrong by
about its own half-length. A script can do the geometry exactly.

- **`cameras.json`** gives, per camera, the mount (CARLA vehicle frame: x forward, y RIGHT, z up,
  yaw + = right) and the pinhole intrinsics of every file a percept writes, keyed by kind
  (`jpg`, `full_jpg`, `depth_npy`, `inst_png`). Use the intrinsics of the file you load.
- With the code tool on, each percept also writes **`<cam>_full.jpg`** at native resolution.
- **Ground plane.** A pixel on the road at row v below the horizon is at forward distance
  `z ~ fy . h_cam / (v - cy)` in the camera frame (camera height `h_cam` = mount z, pitch 0), and
  lateral offset `x = (u - cx) . z / fx` (right positive). Rotate by the mount yaw and add the mount
  position to get the vehicle frame, then flip y to get the probe's ego `left`. The contact point
  of a car with the road is the bottom of its body in the image, which is what this projects.
- **Your own car is in the frame**: the bottom rows of `CAM_FRONT` and `CAM_BACK` show the ego's
  bonnet and boot. Anything a script finds there is you.
- **Measure to bodies.** Ego-frame distances are to your origin; your bumper is `ego_body.front_m`
  ahead of it (Sec. 5.1), and `clearance points=...` does that subtraction for you.
- Build up a small library across the drive (`lib.py` imported by short scripts) rather than
  rewriting the same projection each time: a script that worked at step 200 is free at step 900.
- Pausing is free; script run time is not counted against the route. Keep each script under the
  tool's timeout (120 s).

## 8c. The perception service

When the prompt names a perception service, your scripts may call it -- and no other network
address. It runs learned models on a camera image, so its answers are estimates, as good as the
models (Bench2Drive-eligible: they see only your cameras). From a script:

```python
from reins.perception_client import PerceptionClient
pc = PerceptionClient()                               # address from the environment
depth = pc.depth(path, f_px=fx)                       # HxW float32, metres along the optical axis
labels, segments = pc.segment(path, prompts=["car", "pedestrian", "bicycle", "truck"])
# labels: HxW int32 segment id (0 = none); segments: [{"id", "label", "score", "area", "bbox": [x0,y0,x1,y1]}]
```

`path` is a frame file a percept returned; outputs are at that image's resolution, so use the
matching intrinsics. Pass that image's `fx` from `cameras.json` as `f_px`: a model that would
otherwise guess the field of view then uses the true one (a model that does not need it ignores it). `pc.info()` says which models are loaded and whether `segment` honours free
`prompts` (an open-vocabulary model) or returns a fixed label set. Monocular metric depth is
typically good to ~5-10% at 10-30 m and worse far away or on glass; prefer the median over an
object's mask to any single pixel.

## 8d. Ground-truth arrays (dense track)

On `access: dense` each percept also writes, per camera:

- `<cam>_depth.npy`: float16 HxW, metres along the optical axis (exact).
- `<cam>_inst.png`: 3-channel uint8. Read with `cv2.imread(p)[..., ::-1]`: channel 0 is the
  semantic tag (names in `cameras.json` `semantic_tags`: 14 car, 15 truck, 16 bus, 12 pedestrian,
  18 motorcycle, 19 bicycle, 1 road, 24 road_line, ...), channels 1.256 + 2 an instance id, the
  same for every pixel of one object.

These are exact, but they are pixels, not a scene list: finding the nearest car in your path is
still your script's job. They start from the second tick of the route.

**Your own car is in the pictures.** The ego's bonnet fills the bottom of `CAM_FRONT` and its boot
the bottom of `CAM_BACK`, segmented as a car (one instance id, the same in every camera, at a
depth of 1-2 m). Exclude that instance before looking for the nearest vehicle; the same applies to
a perception model's masks (Sec. 8c), which will report it as a car a few metres away.

## 8e. Privileged extras: who everyone is, the rules, and where your car will go

Some privileged sessions add the following (the prompt says so; `predict` answers only in them).

**Every actor says who it is and how it treats you.** `actors_nearest` entries carry `type`
(e.g. `vehicle.ford.ambulance`), `role` (`scenario` or `background`), `emergency`, the `scenario`
it belongs to, its `behaviour` and `reacts_to_you`, read from the running scenario's code. Take
`reacts_to_you` literally: a flow vehicle "at constant speed" will NOT brake for you, whatever the
gap looks like; background traffic brakes only for a vehicle ahead of it in its own lane.

**`rules`** gives the scorer's rules with the live state it judges you on:
- `stop_sign.scorer_state`: `engaged` (you are in a stop's zone) and `satisfied` (the scorer has
  counted your stop). A stop counts only below 0.1 m/s with your origin within 4 m of the trigger
  centre: `next_on_route.origin_to_trigger_m` and `inside_counting_radius` tell you whether a stop
  here would count. Stopping short and creeping through does not.
- `emergency_vehicle.nearby`: emergency vehicles near you and whether they are in your lane.
  Yielding means leaving their lane, not slowing in it.

**`scenarios`** lists the scenarios on the route within 150 m: `type`, `task` (what you have to
do), `trigger_ahead_m`, whether it has `started`, and its `parameters` (flow speeds, spacing, ...).

**Your own car's motion.** The plan controller is measured (tools/controller_model.json, row
"plus"). It launches at full throttle until it is within 1 m/s of your target: from standstill it
reaches ~3.8 m/s in 1 s and 90% of 9 m/s in ~1.7 s, overshoots by up to ~10%, then holds the target
to about +-0.15 m/s. One exception: the car's automatic gearbox hunts when cruising between 5.0 and
6.7 m/s (+-0.5 m/s swings, and the benchmark forbids holding a gear), so a target_speed in that band
is held at 4.9 or 6.8 m/s, whichever is nearer. `predict` already accounts for this; ask for 4.9 or
6.8 directly if you care which. Within 25% over
the target it coasts; beyond that it brakes gently; asked to stop it brakes fully, from 12 m/s in
~1.2 s and from 5 m/s in ~0.7 s. The first ~0.5 s of a route the car does not move.
It follows your path closely but not exactly: the 95th-percentile sideways error is ~0.05-0.15 m
on gentle paths, ~0.2-0.3 m on a 3.5 m lane change over 15 m at 6-9 m/s or a 20-35 m radius curve,
and up to ~0.4 m on a 12 m radius curve at 6 m/s. Plan your margins on top of that, not inside it.
- `predict waypoints=... [target_speed] [ticks]` returns where the ego will be at each tick of
  that plan -- speed, pose in today's ego frame, and `band_m`, the measured sideways error there.
  Nothing moves.
- `plan_check` (same arguments) adds every nearby actor and parked car: the closest body-to-body
  clearance over the burst with others extrapolated at their current velocity, and `worst_case_m`
  with your band subtracted. Below 0 means your own tracking error alone could make contact.
  Others are extrapolated straight: a vehicle that reacts to you will not keep its velocity, one
  that does not react will.

Use `plan_check` before any plan near another road user, and treat `worst_case_m` as the margin
you actually have.

## 8f. Info extras (camera tracks): the rules, the scenarios, and where your car will go

With info extras on a sensors or dense session, every observe reply also carries:

- `rules`: the scorer's rules as text (where a stop counts, which light is yours, yielding to an
  emergency vehicle, collisions, and `min_speed` events, which are logged but never penalised).
  There is no live scorer state here: on these tracks you judge it yourself.
- `scenarios`: each scenario on the route, what it is and what to do, and roughly how far ahead it
  starts (straight-line forward distance from your GNSS pose estimate).

`predict` works as in Sec. 8e. `plan_check` needs the obstacles from you, from your own perception, as
`obstacles=[[fwd,left,length,width],...]`, optionally with `v_fwd,v_left` and then `yaw_rel_deg`. It
checks the plan against them body to body, the same way it does on the privileged track. It is only
as good as your estimates: a car you have not seen, or put in the wrong place, is not checked.

## Replies that tell you something changed (all tracks)

- `notices` in a driving reply: a `target_speed` inside the band where the gearbox hunts is run at a
  nearby speed instead (the notice says which). A negative throttle is applied as 0.
- **There is no reverse.** If you are stopped against something, steer away with positive throttle.
  Do not steer hard while stopped against it, and do not wait for the car to roll back.
- `plan_check` returns `binding`: which obstacle limits the plan and which way to move. If both sides
  bind, it says "pinched": then no sideways shift helps, so change the timing or the speed.
  `warnings` flags a burst that ends mid-turn, arcs tighter than about 8 m radius (the real heading
  overshoots the plan there), and plans beyond what the controller was measured on.
- Privileged observe: `left_the_list` names actors that dropped out of `actors_nearest`, and says
  whether each is still there but beyond `k`, or gone.

## 9. Hard-won lessons (both tracks)

- **Short bursts near other road users.** Long advances on a stale read are how cars get
  rear-ended. Nosing into a stopped vehicle can wedge the ego in an **unrecoverable traffic-manager
  gridlock** (pinned front and back; nothing moves even at full throttle).
- **Gap acceptance** (unprotected turns, merges): time the gap to each conflicting vehicle, commit
  only when the whole manoeuvre fits, and do not stop halfway across a lane.
- **Stop signs**: come to a full stop (speed ~ 0) at the line before proceeding.
- **Red lights**: stop as close to the stop line as you can **with the signal still in view**.
  There is a band, and both edges cost you. Too far back and it is unreadable: a signal is a handful
  of pixels at 30 m and only a few more at 15 m, so pulling up ten metres short of the line is not
  the cautious choice -- it parks you outside the range at which you can read the one thing you are
  waiting on, and no amount of re-reading fixes an image that cannot answer the question. Too close
  and it leaves the frame entirely: `CAM_FRONT` sees about 62 degrees vertically from a 1.7 m mount,
  so a signal on a mast arm 5 m up drops off the top of the image inside roughly 5 m, and one 6 m up
  inside about 7 m. If the signal has vanished from the top of the frame you are too close to read
  it, not looking at a dark lamp -- check a signal head further away, or the cross traffic, rather
  than trusting your last reading.
  Between those limits, keep re-reading it: signals change, so a colour you read a while ago is
  stale, and a lamp you cannot resolve is unknown rather than still-what-it-last-showed. Cross
  traffic and the cars around you are corroborating evidence -- if the queue beside you moves off
  and nothing is crossing, your own reading is probably out of date.
- **Emergency vehicles**: a vehicle with flashing lights behind you has priority, and yielding is
  not finished until it is actually **past you**. It wants the lane you are in, so **get out of that
  lane**: change lane if there is one, or pull clear onto the shoulder. Slow enough to make the move
  safely and make it promptly -- decisiveness is the point. **Do not stop in its lane.** A following
  emergency vehicle stops behind you, the gap freezes, and it can never get by; standing still in
  front of one is the one action that guarantees it never passes, however far right you sit. It
  approaches from behind, so it is only ever visible in `CAM_BACK`; nothing in the route, the front
  cameras or the ego sensors will warn you.
- **Privileged `collision_contacts` counts contacts, not scored collisions.** The leaderboard counts
  sustained contact as one event; scored infractions are in `status.score`.
- **Blocked timer**: standing still for 60 s outside a scenario fails the route. Waiting at a light
  is fine if you move off when it turns green.
- **Keep up with the flow of traffic.** Driving far below the speed of the traffic around you is an
  infraction, not a safe default.

## 10. Operating efficiently

- **Use all the cameras.** A percept writes a JPG from every one, and the side and rear views show
  things the front simply cannot. Opening an image costs tokens and it stays in your context, but
  driving on a partial view costs far more than the tokens save. In particular, a vehicle closing on
  you from behind, an emergency vehicle, or traffic you are about to pull in front of appears in
  none of `CAM_FRONT`, the route or the ego sensors: nothing gives you a cue to look, so the rear
  check has to be unconditional rather than something you do when the forward view looks ambiguous.
- `render_bev` is worth a call when the geometry is unclear (privileged).
- Deliberation is free; the tick budget is not. Don't creep for no reason. On an empty straight
  road take *longer bursts* rather than fewer looks -- with `percept=true` the look is already in
  the reply, so the thing to economise is ticks per decision, never decisions per route.
- An advance returning `route_end` means the evaluator stopped the drive. Navigation progress can
  reach 100% before that reply, and a connection closed without a reply leaves the outcome unknown.
  After the session, the operator gets official completion, penalty and driving score from
  `result.json`.

## 11. Artifacts

`SESSION_DIR/`: `result.json`, `session.json` (access, seed, commit), `commands.jsonl` (every command
with wall time), `decisions.jsonl` / `decisions.txt` (your driving commands, justifications and
outcomes), `trajectory.jsonl` (per-tick pose and control; the GNSS estimate on the sensors track),
a CARLA recording of the whole simulation, `frames/`, `camera_log/`, `evaluator.log`, `carla.log`,
`probe_done.json`.
`python tools/make_video.py SESSION_DIR` turns `camera_log/` into an mp4. On the sensors track,
see `benchmark/PROTOCOL.md` rule 6 before opening any of these mid-run.
\end{lstlisting}

\clearpage
\subsection{How the agents drive}
\label{sec:appendix:analysis}

\begin{table*}[t]
\caption{\textbf{How often agents act.}
Medians per route: driving decisions per route, and per decision the tool calls, camera images opened and scripts run; driven ticks per decision; wall-clock minutes per route.
\cfgBEV{} rows: all 220 Bench2Drive routes. \cfgDepSeg{} rows: dev10.
$^{*}$Each image takes Gemini two tool calls, one to fetch it and one to open it.}
\label{tab:turns}
\centering\footnotesize
\begin{tabular}{@{}lcccccc@{}}
\toprule
Model & Decisions & Tool calls & Images & Scripts & Ticks & Minutes \\
      & / route & / decision & / decision & / decision & / decision & / route \\
\midrule
\multicolumn{7}{@{}l}{\cfgBEV: \emph{BEV segmentation tool, 220 routes}} \\[2pt]
GPT-6.2 Sol     & 21 & 6.0 & 3.5 & 1.0 & 21 & 5.7 \\
Gemini 4 Neon   & 22 & 7.9$^{*}$ & 2.7 & 1.1 & 20 & 19.5 \\
Claude Opus 5.5 & 29 & 4.2 & 1.4 & 1.1 & 22 & 12.2 \\
\midrule
\multicolumn{7}{@{}l}{\cfgDepSeg: \emph{depth and segmentation tools, dev10}} \\[2pt]
Claude Sonnet 5 & 30.5 & 3.5 & 1.7 & 0.3 & 23 & 14.4 \\
Claude Haiku 5.5 & 27.5 & 3.6 & 1.6 & 0.1 & 22 & 8.7 \\
\bottomrule
\end{tabular}
\end{table*}

\begin{table*}[t]
\caption{\textbf{Tools requested by the agents.}
Share of drives whose debrief names each tool under ``what would have helped'', on the 220 Bench2Drive routes with the BEV segmentation tool, and the purpose the agents give for it.
Matched by keywords.}
\label{tab:requested_tools}
\centering\small
\begin{tabular*}{\textwidth}{@{\extracolsep{\fill}}lcccl@{}}
\toprule
Requested tool & GPT-6.2 Sol (\%) & Gemini 4 Neon (\%) & Claude Opus 5.5 (\%) & Purpose given by the agents \\
\midrule
Object tracking     & 56 & 45 & 58 & speeds and closing rates of others \\
Swept-path check    & 52 & 18 & 17 & the whole body along a plan \\
Lane geometry       & 37 & 50 & 82 & a stable lane estimate \\
Traffic-light state & 24 & 13 & 14 & reading distant signals \\
Better depth        & 12 & 5  & 6  & range to distant objects \\
\bottomrule
\end{tabular*}
\end{table*}

\begin{table*}[t]
\caption{\textbf{Where the agents fail.}
Share of the 220 Bench2Drive routes (\%) in which each infraction occurs at least once, with the BEV segmentation tool.
``Route not completed'' counts routes that ended early, because the time budget ran out or the car stayed blocked.}
\label{tab:infractions}
\centering\small
\begin{tabular*}{\textwidth}{@{\extracolsep{\fill}}lccc@{}}
\toprule
Infraction & GPT-6.2 Sol & Gemini 4 Neon & Claude Opus 5.5 \\
\midrule
Collision with a vehicle     & 17.7 & 7.7  & 18.2 \\
Collision with the layout    & 5.0  & 2.7  & 7.7 \\
Collision with a pedestrian  & 2.3  & 0.9  & 1.8 \\
Red light                    & 2.7  & 0.5  & 5.5 \\
Stop sign                    & 0.9  & 0.0  & 3.2 \\
Emergency vehicle not yielded & 0.9 & 0.0  & 2.3 \\
Outside the route lanes      & 5.9  & 9.1  & 10.9 \\
Route not completed          & 4.1  & 0.0  & 5.0 \\
\midrule
Success rate                 & 69.5 & 83.2 & 56.4 \\
\bottomrule
\end{tabular*}
\end{table*}

\begin{table}[t]
\caption{\textbf{Tool usage.}
Average number of calls per route to each command of the harness, and share of routes in which it is called at least once (in parentheses), on the 220 Bench2Drive routes with the BEV segmentation tool.
Every \texttt{apply\_plan} also returns the next observation, so \texttt{percept} is called on its own about once per route.
The plan predictor and checker exist only in the privileged configurations.
Bottom: the perception library's functions, which the agents call from their scripts; \texttt{scene.render} draws the BEV segmentation as a top-down picture of the road, lanes and boxes.}
\label{tab:tool_usage}
\centering\footnotesize
\setlength{\tabcolsep}{3.5pt}
\begin{tabular}{@{}lccc@{}}
\toprule
Command & Sol & Gemini & Opus 5.5 \\
\midrule
\texttt{percept}     & 1.2 (100) & 1.0 (100) & 1.5 (100) \\
\texttt{clearance}   & 2.6 (83)  & 1.5 (47)  & 3.9 (76) \\
\texttt{apply\_plan} & 26.3 (100) & 19.3 (100) & 23.4 (100) \\
\texttt{hold}        & 1.4 (6)   & 7.5 (64)  & 7.5 (65) \\
\texttt{set\_control}& 0.2 (4)   & 0.2 (5)   & 0.6 (9) \\
\midrule
Scripts run          & 26.1 (100) & 30.9 (100) & 36.3 (100) \\
\midrule
\multicolumn{4}{@{}l}{\emph{Perception library, routes whose scripts call it (\%)}} \\[2pt]
Boxes, lanes, lights (\texttt{scene.read}) & 100 & 100 & 100 \\
BEV picture (\texttt{scene.render})      & 50  & 99  & 99 \\
Lane markings and tracker                  & 83  & 75  & 34 \\
Pixel to road (\texttt{camera})           & 52  & 18  & 58 \\
Zoomed crops (\texttt{zoom})              & 11  & 54  & 66 \\
Depth and masks (\texttt{objects})        & 9   & 31  & 36 \\
\bottomrule
\end{tabular}
\end{table}

\paragraph{Decisions and looks.}
On the 220 Bench2Drive routes with the BEV segmentation tool, Sol and Gemini decide about as often, 21 and 22 times per route, while Opus~5.5 decides more often, 29 times, with fewer tool calls and images per decision (\autoref{tab:turns}).
Sol opens the most images per decision, 3.5, and finishes a route in under six minutes of wall-clock time; Gemini takes nearly twenty, partly because each image costs it two calls.
With the depth and segmentation tools, Sonnet and Haiku decide as often as the larger models but run a script on few of their decisions.

\paragraph{What the agents ask for.}
In their debriefs, all three agents most often ask for object tracking with velocities, on 45 to 58\% of routes (\autoref{tab:requested_tools}): the BEV segmentation tool gives positions and rough speeds at one instant, and the agents estimate closing speeds by comparing looks themselves.
Beyond that, they differ.
Sol asks for a check of its whole body along a plan on half of its routes, three times as often as the others, and Opus~5.5 asks for a stable lane estimate on 82\% of its routes.
Few ask for better depth once they have the BEV segmentation tool's boxes.

\paragraph{How they fail.}
Collisions with vehicles dominate the infractions of every agent (\autoref{tab:infractions}).
Gemini has about half the collisions of Sol and Opus~5.5 (7.7\% of routes against 18\%) and almost no rule violations, and it completes every route; its most frequent infraction is leaving the route's lanes, on 9.1\% of routes, which reduces the score but does not end the route.
Opus~5.5 runs more red lights and stop signs than the other two.

\paragraph{Which commands they use.}
Driving is almost entirely \texttt{apply\_plan}, about 20 to 26 times per route, and every agent runs 26 to 36 scripts per route (\autoref{tab:tool_usage}).
The agents differ in how they wait: Gemini and Opus~5.5 hold the car in place with \texttt{hold} on about two thirds of their routes, while Sol almost never does and waits instead with short plans at low speed.
The \texttt{clearance} command, which turns estimated obstacle points into clearances to the car's body, is used on 83\% of Sol's routes but only 47\% of Gemini's.
Inside their scripts, every agent reads the BEV segmentation's boxes, lanes and lights on every route, and Gemini and Opus~5.5 also draw it as a top-down picture on nearly every route, against half of Sol's.
Sol leans instead on the lane tracker and on projecting camera pixels onto the road, while Gemini and Opus~5.5 zoom into the camera images far more often (54 and 66\% of routes, against 11\%).

\subsection{Perception ladder}
\label{sec:appendix:ladder}

\begin{table}[t]
\caption{\textbf{Ablation of the harness.}
Driving score (DS) and success rate (SR) on dev10 at each step of the perception ladder (\autoref{sec:method:perception}), one attempt per route.
$^{\dagger}$Mean of three attempts.}
\label{tab:abl_harness}
\centering\footnotesize
\setlength{\tabcolsep}{3pt}
\begin{tabular}{@{}lcccccc@{}}
\toprule
& \multicolumn{2}{c}{GPT-6.2 Sol} & \multicolumn{2}{c}{Gemini 4 Neon} & \multicolumn{2}{c}{Opus 5.5} \\
\cmidrule(lr){2-3}\cmidrule(lr){4-5}\cmidrule(lr){6-7}
Perception & DS & SR & DS & SR & DS & SR \\
\midrule
\cfgCam{} (cameras)        & 79.8 & 60.0 & 91.7 & 70.0 & 85.8 & 60.0 \\
\cfgDepSeg{} (depth, segmentation) & 84.9 & 60.0 & 96.4 & 80.0 & 81.4 & 50.0 \\
\cfgBEV{} (BEV segmentation)  & 92.6 & 60.0 & 95.0 & 90.0 & 82.5 & 70.0 \\
\midrule
\cfgGT{} (ground truth)          & 97.6$^{\dagger}$ & 96.7$^{\dagger}$ & 100.0 & 100.0 & 100.0 & 100.0 \\
\bottomrule
\end{tabular}
\end{table}

\autoref{tab:abl_harness} gives the scores behind \autoref{fig:perception_ladder}, with success rates.
Gemini leads at every step: 91.7 DS from the cameras, 96.4 and 95.0 with the two learned tools, and 100 with the ground truth.
Opus~5.5 drives about equally with the two learned tools.
With the BEV segmentation tool, Gemini scores 95.0 DS on dev10, ahead of Sol (92.6) and Opus~5.5 (82.5), and it also leads on the full benchmark, with 94.5 DS against 87.1 and 82.9 (\autoref{tab:bench2drive}).

\subsection{\texorpdfstring{Driving without camera images}{Driving without camera images}}
\label{app:no_pixels}

\lstdefinestyle{bevmap}{basicstyle=\ttfamily\fontsize{5.2}{5.9}\selectfont, columns=fixed, keepspaces=true,
  literate={V}{{\textcolor{reinsSol}{V}}}1 {O}{{\textcolor{reinsHaz}{O}}}1 {X}{{\textcolor{reinsHaz}{X}}}1
           {@}{{\textcolor{reinsAcc}{\textbf{@}}}}1 {*}{{\textcolor{reinsPer}{*}}}1}
\begin{figure*}[t]
\centering
\begin{minipage}[t]{0.42\textwidth}\vspace{0pt}
  \begin{tikzpicture}
    \node[inner sep=0, anchor=north west] (cam) at (0,0) {\includegraphics[width=\linewidth]{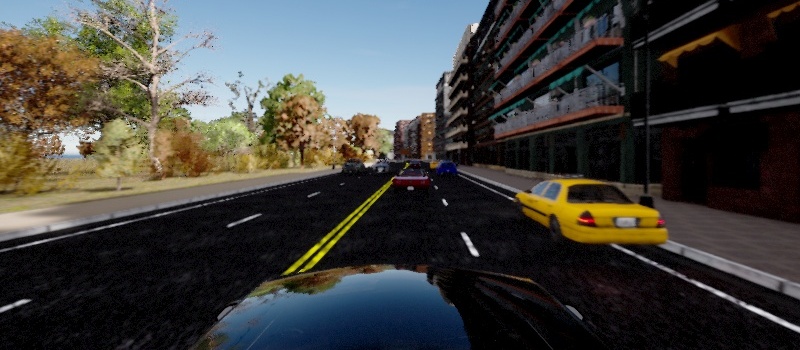}};
    \node[photo tag, fill=reinsHaz, anchor=north west] at ([shift={(2pt,-2pt)}]cam.north west) {the camera image Gemini never saw};
    \node[photo note, anchor=south east, font=\sffamily\tiny] at ([shift={(-2pt,2pt)}]cam.south east) {badly parked taxi, right lane};
  \end{tikzpicture}\\[3pt]
  {\scriptsize\sffamily\bfseries What its script printed instead (excerpt):}
\begin{lstlisting}[basicstyle=\ttfamily\fontsize{5}{5.8}\selectfont, columns=fixed, keepspaces=true, aboveskip=1pt, belowskip=0pt]
=== TFV6 OBJECTS (11) ===
[1] obstacle fwd=[ 4.8, 10.4] left=[-5.5,-3.0] spd= 0.0 gap= 3.17m
[4] vehicle  fwd=[15.3, 20.1] left=[-1.5, 0.5] spd=15.8 gap=12.81m
[3] vehicle  fwd=[-19.1,-14.3] left=[-0.1, 2.1] spd= 8.8 gap=11.83m
lane centre +0.10 m (+ = left of you), width 2.80 m
\end{lstlisting}
\end{minipage}\hfill
\begin{minipage}[t]{0.2\textwidth}\vspace{0pt}
  {\scriptsize\sffamily\bfseries Its map of the scene}\\[1pt]
\begin{lstlisting}[style=bevmap, aboveskip=0pt, belowskip=0pt]
 40m | .....|VVVVVV|VVV*#|
 38m | .....|VVVVVV|VVVVVV
 36m | .....|VVVVVV|VVVVVV
 34m | .....|##|##||##|VVV
 32m | .....|##|##||##|##|
 30m | .....|##|##||#||##|
 28m | .....|##|##||#|###|
 26m | ....||##|##||#|###|
 24m | ....||##|#||##|###|
 22m | ....||##|#||##|###|
 20m | ....|##||#||VV|*#||
 18m | ....|##||#||VV|##||
 16m | ....|##|##||VV|##|.
 14m | ....|##|##||##|##|.
 12m | ....|##|##||##|##|.
 10m | ....|##|##||##*OOO.
  8m | ....|##|##||##|OOO.
  6m | ....|##|##||#|*OOO.
  4m | ...||##|##||#|*#X|.
  2m | ...||##|##|##|##||.
  0m | ...|###|#||#@|##|..
 -2m | ...|VVV|#||##|##|..
 -4m | ...|VVVVVV|##|##|..
 -6m | ...|VVVVVV|##|##|..
 -8m | ...|##|VVV|##|##|..
       2109876543210123456
       +12...0...-6 (left m)
\end{lstlisting}
\end{minipage}\hfill
\begin{minipage}[t]{0.34\textwidth}\vspace{0pt}
  {\scriptsize\sffamily\bfseries Its decision}\\[2pt]
  {\scriptsize\itshape ``Centered in the left adjacent lane (centre +0.10\,m, width 2.80\,m, heading $-$2.8\,deg). Passing obstacle [1] in the right lane (fwd 4.8--10.4\,m, left $-$5.5 to $-$3.0\,m) with $>$1.7\,m lateral clearance; additional slow/stopped vehicles [6] and [10] ahead in the right lane at fwd 33--50\,m mean we should remain in the left lane. Lead car [4] in our lane is 12.8\,m ahead pulling away ($\sim$15.8\,m/s) [...] Tracking the left-lane centreline smoothly at 12.5\,m/s for 1.5\,s (30 ticks).''}\\[4pt]
  {\scriptsize\sffamily Map legend: {\ttfamily\textcolor{reinsAcc}{\textbf{@}}} the car, {\ttfamily\textcolor{reinsSol}{V}} vehicles, {\ttfamily\textcolor{reinsHaz}{O}}/{\ttfamily\textcolor{reinsHaz}{X}} obstacle, {\ttfamily\textcolor{reinsPer}{*}} route, {\ttfamily |} lane markings, {\ttfamily \#} road; rows every 2\,m (forward), columns every 1\,m (left to right).}
\end{minipage}
\caption{\textbf{Gemini 4 Neon passes a badly parked taxi without camera images.}
Fail2Drive in-distribution route, DS 100.
Its own script queries the BEV segmentation tool, prints the detected objects and draws a character map of the scene, 2\,m per row and 1\,m per column, from which Gemini plans the pass with 1.7\,m of clearance.
The map is the script's output, verbatim, cropped to 40\,m ahead to 8\,m behind; the object rows are shortened.}
\label{fig:no_pixels}
\end{figure*}

\begin{table}[t]
\caption{\textbf{Gemini 4 Neon with and without camera images.}
Blind: the first runs, in which Gemini could not open any image and read only part of the operator guide (\autoref{app:no_pixels}).
Sighted: the reruns reported in the main paper.
Driving score (DS) and success rate (SR); one attempt per route.}
\label{tab:blind_gemini}
\centering\footnotesize
\setlength{\tabcolsep}{4pt}
\begin{tabular}{@{}llcccccc@{}}
\toprule
& & \multicolumn{2}{c}{Blind} & \multicolumn{2}{c}{Sighted} & \multicolumn{2}{c}{Change} \\
\cmidrule(lr){3-4}\cmidrule(lr){5-6}\cmidrule(l){7-8}
Benchmark & Perception & DS & SR & DS & SR & DS & SR \\
\midrule
Bench2Drive (220 routes) & \cfgBEV{} & 87.8 & 67.3 & 94.5 & 83.2 & $+$6.7 & $+$15.9 \\
\midrule
Fail2Drive, in-distribution & \cfgBEV{} & 80.2 & 80.0 & 86.5 & 90.0 & $+$6.3 & $+$10.0 \\
Fail2Drive, generalization & \cfgBEV{} & 76.7 & 73.0 & 86.9 & 92.0 & $+$10.2 & $+$19.0 \\
\midrule
dev10 & \cfgCam{} & 54.8 & 20.0 & 91.7 & 70.0 & $+$36.9 & $+$50.0 \\
dev10 & \cfgDepSeg{} & 93.5 & 80.0 & 96.4 & 80.0 & $+$2.9 & 0.0 \\
dev10 & \cfgBEV{} & 88.1 & 60.0 & 95.0 & 90.0 & $+$6.9 & $+$30.0 \\
\bottomrule
\end{tabular}
\end{table}

\paragraph{What happened.}
After the first runs, we found that Gemini's drives were made without access to camera pixels and with part of the operator guide missing.
Gemini's command-line harness returns images, and any document longer than about 10\,KB, as files for the model to open with its own file reader, which our isolation layer denied.
Gemini therefore never saw a camera image, and of the operator guide it read only the first four sections and the last two: the sections on frames, the five questions, driving with plans, the tools and the lessons (Sections 5 to 9) were missing, while the driving skill, the protocol and the perception library's documentation were intact.
After fixing the harness, we reran every Gemini evaluation; all the Gemini results in the main paper are from these sighted reruns.

\paragraph{What the blind runs show.}
\autoref{tab:blind_gemini} compares them with the sighted reruns. These first runs form an unplanned ablation: an agent that never sees a camera image, and lacks the guide's sections on control and speed but keeps the driving skill, which states the waypoint rule.
On the same 220 Bench2Drive routes, the blind agent reaches 87.8 DS and the sighted one 94.5: pixels are worth 7 DS, but most of the driving survives without them.
Blind, Gemini drives through text: the BEV segmentation tool's boxes, which it tabulates with its own scripts and, on 80 of the 220 routes, draws as a character map of the scene (\autoref{fig:no_pixels}); with SAM~3 and Depth~Pro~2, it writes a back-projection pipeline from scratch on every route.
Given the pixels, it stops drawing character maps and looks instead at the bird's-eye picture that the perception library renders from the BEV segmentation, a median of 18 times per route on 202 of the 220 routes, and at its own overlays on the camera images; it also spends more, 16 million tokens per route against 6 million when blind.
Vision matters most where the tools give nothing: from the cameras alone, blind Gemini reaches 54.8 DS on dev10 and sighted Gemini 91.7.
On the Fail2Drive scenarios whose obstacles fall outside the BEV segmentation tool's classes, such as walls, fully blocked roads and unusual objects, blind Gemini also loses more than Sol (35\% of its harmonic mean on the behavior scenarios, against 23\%); sighted, it loses 13\%.

\subsection{Toward a minimal operator guide}
\label{app:minimal_guide}
The guide ablation (\autoref{tab:abl_guide}) shows that the control section carries most of the guide's value.
To find which rules of the road a minimal guide should keep, we compare three guides with GPT-6.2 Sol on 12 Bench2Drive routes chosen for emergency vehicles, stop signs, red and green lights and opposing red-light runners, twice per route, with \cfgDepSeg{} and \cfgBEV{} perception (\autoref{tab:minimal_guide}).
\emph{Control + five questions} keeps the control section and the five questions (1{,}823 words, a third of the full guide); the third guide adds to it one section of 165 words, below, on emergency vehicles, stop signs and traffic signals.
The full guide is a reference.

\begin{table}[t]
\caption{\textbf{Toward a minimal operator guide.}
GPT-6.2 Sol on 12 Bench2Drive routes chosen for traffic controls, two attempts per route (24 drives per guide).
Yields: emergency vehicles yielded to, out of 6 drives. Stop and red: infractions on the 6 drives of each kind.
Input tokens are summed over all 24 drives.}
\label{tab:minimal_guide}
\centering\footnotesize
\setlength{\tabcolsep}{4pt}
\begin{tabular}{@{}lrcccccc@{}}
\toprule
Guide & Words & DS & RC & Yields & Stop & Red & Input tok. \\
\midrule
Full guide                         & 6{,}252 & 80.1 & 98.3 & 4/6 & 0 & 5 & 68.5M \\
Control + five questions           & 1{,}823 & 82.5 & 100.0 & 0/6 & 2 & 3 & 42.1M \\
\quad + traffic controls           & 1{,}988 & 78.7 & 95.9 & 4/6 & 0 & 4 & 44.0M \\
\bottomrule
\end{tabular}
\end{table}

\paragraph{Results.}
Without the added section, Sol never yields to an emergency vehicle: in its justifications, it does not mention the ambulance behind it.
With it, it checks the rear view, recognises the ambulance and clears the lane on four of six drives, as often as with the full guide, and with no contact against two for the full guide.
The stop-sign rule removes the two stop infractions of the compact guide.
The signal rule does not reduce red-light infractions; in 11 of the 12 red-light events, the agent's last justification describes a green light or a light for another approach, which points at perception or the scorer's stop line rather than at the rule.
Mean driving scores are within noise: the added section costs 3.9 DS, all of it on one route with a red-light runner, and gains 2.2 DS on the other 11.
A compact guide thus drives as well as the full one with under a third of the words and 39\% fewer input tokens, and specific procedures fix specific failures where general advice does not.
We suggest growing a guide this way: one procedure at a time, tested on the scenarios it targets, with event outcomes in addition to the driving score.

\paragraph{Added section.}
\begin{lstlisting}[style=agentdoc]
## Emergency vehicles, stop signs, and signals

- **Emergency vehicle:** Check the rear view on every decision. If an emergency vehicle is approaching with lights flashing, promptly clear its lane into a safe adjacent lane or onto the shoulder. Keep moving until you are clear of its path. Verify it has passed before returning.
- **Stop sign:** Locate your lane's stop line and satisfy Q3's full stop there. If sightlines are blocked, stop at the line first, then creep forward in short bursts to check for conflicting traffic. Proceed only when the whole maneuver fits.
- **Traffic signal:** Identify the head that governs your lane and turn. Stop at the line on red or amber while keeping an applicable head visible. If it disappears above the image or cannot be read, use another view or a farther head for the same movement. Re-check the phase while waiting and confirm the junction is clear before moving on green. Treat an unreadable or stale phase as unknown.
\end{lstlisting}

\subsection{Sway and token use}
\label{app:sway_tokens}

\begin{table}[t]
\caption{\textbf{Sway on dev10.}
Root-mean-square distance between the car's path smoothed over one second and over six seconds, from the simulator's ground-truth pose, while driving faster than 3\,m/s.
Median over routes; routes with less than 10\,s at that speed are left out.}
\label{tab:sway}
\centering\footnotesize
\begin{tabular}{@{}llcc@{}}
\toprule
Driver & Perception & Sway (cm) & Routes \\
\midrule
Scripted driver (\autoref{app:scripted}) & \cfgBEV{} & 22 & 8 \\
GPT-6.2 Sol & \cfgCam{} & 35 & 7 \\
GPT-6.2 Sol & \cfgBEV{} & 47 & 7 \\
Gemini 4 Neon & \cfgBEV{} & 48 & 7 \\
\bottomrule
\end{tabular}
\end{table}

\paragraph{Sway.}
The driving score does not see how smoothly a car holds its path.
We measure sway from the simulator's ground-truth pose: the root-mean-square distance between the car's path smoothed over one second and over six seconds, while it drives faster than 3\,m/s (\autoref{tab:sway}).
With the same controller, the scripted driver sways 22\,cm around its own path, and the agents 35 to 48\,cm: each new plan starts from a slightly different line, and the controller follows each one faithfully.

\paragraph{Token use.}
Most of an agent's tokens re-read its own past.
On the dev10 runs of \autoref{tab:turns_main}, the share of all tokens that are the cached conversation, sent again with every model call, is 96.5\% for GPT-6.2 Sol, 96.9\% for Gemini~4~Neon, 98.2\% for Claude Opus~5.5, 98.1\% for Claude Sonnet~5 and 97.9\% for Claude Haiku~5.5, from each run's own usage totals.
The observations and tool outputs of every previous decision stay in the context, while a decision needs only the latest observation and a short memory.

\subsection{Reference drivers}
\label{app:reference}
\autoref{fig:perception_ladder} shows two drivers without a language model.
The camera-only TransFuser v6, the same checkpoint whose perception the agents query, driving on its own with its own planner, reaches 97.0 DS on dev10 (91.6 on all 220 routes~\citep{https://doi.org/10.48550/arxiv.2512.20563}); it was trained on CARLA driving data.
The scripted driver uses the agent's loop and the BEV segmentation tool, but fixed rules in place of the model: it answers the operator guide's five questions from the tool's boxes, lane markings and traffic-light states, and drives with the speeds and burst lengths most common in the agents' own decisions.
It reaches 61.8 DS, against 92.6 for Sol and 95.0 for Gemini with the same perception.
It matches the agents on following, stopping for a crossing pedestrian and passing a hazard on the side, and falls behind where the agents measure speeds across two looks and time a commitment (judging from Opus~5.5's decision logs on the same routes), such as leaving a parking space, a cut-in, or passing construction between oncoming cars.

\subsubsection{Scripted driver}
\label{app:scripted}
The scripted driver measures what the operator guide and the BEV segmentation tool give without a language model.
It runs the same loop as the agents, with the same daemon, controller and perception service, and never opens an image.
\begin{itemize}
    \item \textbf{Perception.} The BEV segmentation tool's boxes, lane markings and traffic-light states, read through the same library the agents use.
    \item \textbf{Decision.} The operator guide's five questions in order (slow zone, leading vehicle, stop line, path conflict, overtaking); each command carries their answers as its justification, like the agents'.
    \item \textbf{Parameters.} Taken from the agents' own decisions on about 1{,}000 camera-only drives: cruise at 6.8 to 8.0\,m/s, 4.9\,m/s in slow zones, bursts of 20 ticks on open road and 6 to 10 near road users, and passes that step at least 2.2\,m aside.
    \item \textbf{Extra rules.} Leave the lane for a moving emergency vehicle; remember a stationary object close ahead for 1.5\,s after it drops out of view; check the target lane before any sideways move that is not a turn; treat anything that has blocked the car for 25\,s as an obstacle to pass.
\end{itemize}
Its rules went through five versions, each revised after failures on dev10 (59.1, 36.0, 47.1 and 61.8 DS for the versions scored on all ten routes), without looking at the agents' drives of the same routes; we report the last version.
It is an analysis tool, not a tuned baseline.

\end{document}